\documentclass{article}

\usepackage[dblblindworkshop,final]{neurips_2026}
\workshoptitle{Robot Learning with World Models}

\usepackage[utf8]{inputenc}
\usepackage[T1]{fontenc}
\usepackage{hyperref}
\usepackage{url}
\usepackage{booktabs}
\usepackage{multirow}
\usepackage{amsfonts}
\usepackage{amsmath}
\usepackage{nicefrac}
\usepackage{microtype}
\usepackage{xcolor}
\usepackage{graphicx}
\graphicspath{{figures/}}
\usepackage{algorithm}
\usepackage{algpseudocode}
\usepackage{placeins}

\title{Spectral Latent World Models for Cadence-Flexible Planning}

\author{%
  Manoj Alwani \quad Baishali Chaudhury \quad Himanshu Sharma \quad Chun-Hao Liu \\
  \textbf{Jae Oh Woo \quad Sungmin Hong \quad Divya Bhargavi} \\
  Amazon Web Services \\
  \texttt{\{malwani, baishch, ihimanss, chunhaol, jaeohwoo, hsungmin, dbharga\}@amazon.com} \\
}

\begin{document}

\maketitle

\begin{abstract}
  Latent world models for planning are \emph{grid-locked in time}: an autoregressive
  predictor trained at frameskip~5 emits latents only on its 5-frame grid, and predicting all
  action-prefix latents in one parallel pass lands them on the same block boundaries, so a
  controller replanning on a finer clock must round or interpolate. We present
  \textbf{Spectral WM}, which emits a whole chunk of future latents in one forward pass as
  temporal DCT coefficients in a basis fixed to the window's full raw-frame resolution, a
  \emph{curve} rather than a sequence of hops, so a state at \emph{any} raw-frame offset is a
  single inverse-transform readout at identical cost. A single Spectral WM checkpoint,
  deployed without retraining, holds its success as replanning is refined from every 25
  frames to every frame, leading the strongest autoregressive off-grid
  strategy at every-frame replanning by $+5.8$\,pp on average. The same trunk with a plain
  five-latent head and linear interpolation (\emph{Direct}) matches Spectral WM (at $91.8$) and has lower off-grid latent error, so the robustness comes from one-shot chunk
  prediction; the DCT curve adds a native off-grid readout at identical cost, but no
  measurable gain in success. Rerun in one harness at the on-grid cadences, Spectral WM has
  the best average of five predictors in every planner and cadence block, within seed noise
  of Direct; its margin over the released Fast-LeWM checkpoint is significant pooled across
  environments under Standard CEM, not in most environments on their own. It plans
  $\sim$3.6$\times$ faster than LeWM. Fine-cadence replanning also needs a stationary
  scoring deadline: a receding one costs LeWM and Fast-LeWM $8$--$64$\,pp at
  their worst cadence.
\end{abstract}

\section{Introduction}
\label{sec:intro}

Latent world models paired with sampling-based model predictive control (MPC) are a
strong recipe for visual
control \citep{maes2026lewm, hafner2023dreamerv3, hansen2024tdmpc2}. The dominant
predictor is autoregressive (AR): predict the next latent from the current one and an
action, repeat $H$ times per candidate plan. This is grid-locked in two senses. A horizon
of $H$ costs $H$ sequential grid steps, and the rollout runs thousands of times per plan, so
the predictor dominates planning time; 
worse, the model produces states only
on its training time grid, leaving a controller that replans on a finer clock nothing to
score between hops. Removing the rollout does not remove the grid: Fast-LeWM
\citep{fastlewm2026} predicts every action-prefix latent in one parallel pass, yet those
latents land on the same action-block boundaries. We target the grid.

We study \textbf{Spectral WM}, a non-autoregressive predictor
\citep{gu2018nonautoregressive} that predicts the temporal
DCT coefficients of the upcoming latent trajectory in one forward pass, in a basis fixed
to the full raw-frame resolution of one planning window (the \emph{canonical basis}).
The prediction is a \emph{curve}, not a sequence of hops: decoding a state at any
raw-frame offset is a single inverse-transform readout at identical cost. We isolate this representation by reusing a frozen LeWM
\citep{maes2026lewm} encoder and its goal-distance planning cost, swapping only the
predictor. Frequency bases are established on the \emph{action} side, where trajectories
concentrate energy in a few low-frequency DCT modes \citep{zhong2025freqpolicy,
pertsch2025fast, pinneri2020icem}, and inside networks \citep{leethorp2022fnet, li2021fno, farazi2019fdtn};
we instead fix a DCT basis on the temporal axis of the \emph{latent-state} prediction,
unlike \emph{learned} operator bases \citep{brunton2022koopman}. Temporal granularity has
been treated via \emph{discrete} scales \citep{shaj2023multi, zhang2026hierarchical}; we make
it continuous through the readout. Concurrent discrete-grid predictors (Fast-LeWM, SD-JEPA
\citep{sdjepa2026}) can be composed with our readout (Appendix~\ref{app:related}).

\textbf{Contributions.} Our contribution is a cadence-robust predictor swap and the controls that explain it. (i)~A single Spectral WM checkpoint, deployed without retraining,
holds its success from every-25-frame to every-frame replanning and leads the strongest AR
off-grid strategy at $f{=}1$ by $+5.8$\,pp on average. The spectral curve decodes \emph{any}
raw-frame offset natively, but the same trunk with a plain five-latent head and interpolation
(\emph{Direct}) matches Spectral WM's success, so the gain
comes from one-shot prediction, not the curve (Section~\ref{sec:cadence}).
(ii)~A prerequisite for fine-cadence MPC: the scoring deadline must be stationary, or
success falls by up to $64$\,pp for both grid-locked baselines (Section~\ref{sec:cadence}).
(iii)~No loss in success elsewhere: as a frozen-encoder predictor swap, Spectral WM has the
best average success of five predictors rerun in one harness, in every planner $\times$
cadence block (within seed noise of Direct; significant pooled over Fast-LeWM under Standard
CEM), and cuts per-plan cost $\sim$3.6$\times$ versus LeWM, though not below Fast-LeWM's
(Sections~\ref{sec:planning}--\ref{sec:efficiency}).

\section{Spectral WM}
\label{sec:method}

\begin{figure}[t]
  \centering
  \includegraphics[width=0.70\linewidth]{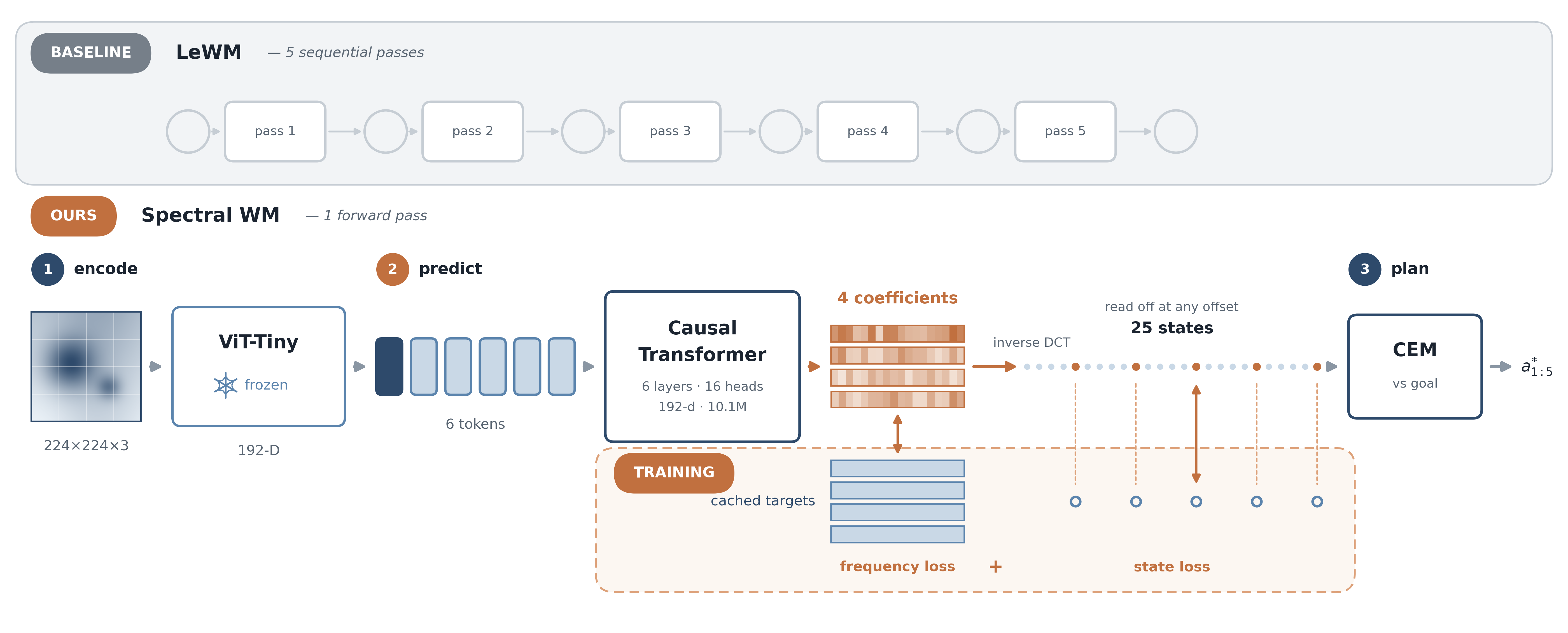}
  \caption{\textbf{Spectral WM pipeline.} A frozen ViT-Tiny encoder gives
    $z_t \in \mathbb{R}^{192}$. Where the AR baseline (LeWM) rolls out $H$ sequential
    grid-locked predictor calls, Spectral WM predicts the whole horizon in one pass as $K$
    temporal DCT coefficients in a canonical $N{=}25$ basis, inverse-transformed at any
    raw frame offset.}
  \label{fig:pipeline}
\end{figure}

\textbf{Setup.} We work in LeWM's setting \citep{maes2026lewm}: MPC with the Cross-Entropy
Method (CEM) scoring candidate action chunks through a dynamics predictor against a goal
latent (Figure~\ref{fig:pipeline}).
Spectral WM is a \emph{predictor swap} (encoder, cost, solver unchanged); one window spans
$H{=}5$ action tokens $=25$ raw frames (frameskip~5), and both baselines (LeWM, Fast-LeWM)
emit latents only at hop offsets $\{4,9,14,19,24\}$ (0-indexed raw frames).

\textbf{One-shot spectral prediction.} A causal transformer (10.1M parameters)
emits $K{=}4$ temporal DCT coefficients in a single forward pass,
\begin{equation}
  \hat{C} \;=\; f_\theta(z_t,\, a_{1:H}) \;\in\; \mathbb{R}^{K \times 192},
  \label{eq:predictor}
\end{equation}
one 192-D vector per retained frequency. With the orthonormal DCT-II basis functions
$\phi_k(n) = \alpha_k \cos\!\big(\tfrac{\pi (2n+1) k}{2N}\big)$, 
($\alpha_0{=}\sqrt{1/N}$, $\alpha_{k>0}{=}\sqrt{2/N}$), the latent at \emph{any}
offset $n \in \{0,\dots,N{-}1\}$ is a direct readout of the truncated inverse transform,
\begin{equation}
  \hat{z}_{t+n+1} \;=\; \sum_{k=0}^{K-1} \phi_k(n)\, \hat{C}_k .
  \label{eq:decode}
\end{equation}
Equation~\eqref{eq:decode} is the mechanism: an off-grid readout costs the same $K$
multiply-adds as an on-grid one. Because $\phi_k$ depends on $N$, we fix the basis to
$N{=}25$, one window's full raw-frame resolution, so one coefficient set decodes at any
resolution.

\textbf{Why $K{=}4$ suffices.} Like robot action trajectories \citep{cao2026hierarchical},
latent windows concentrate their energy in a few low-frequency modes: an orthonormal DCT of
$8{,}000$ real $25$-frame windows per environment puts $93$--$99\%$ of the energy in the
first four on three of four environments. Two-Room is
the informative exception ($\sim$$53\%$); we keep $K{=}4$ fixed across environments
(Appendix~\ref{app:energy}).

\textbf{Two planners.} Two CEM variants differ only in action parameterization:
\emph{Standard CEM} samples the raw chunk $a_{1:H}$ (as in LeWM); \emph{Spectral CEM}
samples the first $k_a{=}3$ action DCT coefficients per dimension and inverse-transforms to
a smooth sequence (akin to colored-noise CEM \citep{pinneri2020icem}).

\textbf{Training.} We train on cached latents with a frequency-weighted coefficient MSE
plus a reconstruction MSE that decodes via Eq.~\eqref{eq:decode} against ground-truth
states, using the \emph{default} variant (reconstruction on the $5$-frame grid; other
variants in Appendix~\ref{app:lossablation}). Optimization mirrors LeWM
(Appendix~\ref{app:training}).

\section{Experiments}
\label{sec:experiments}

\textbf{Setup.} We evaluate on the four LeWM environments with its official pipeline
\citep{maes2026lewm}, using eval seed 42, the default loss, $K{=}4$ for training and
evaluation, and both planners (Table~\ref{tab:envs}).

\subsection{Planning success across environments}
\label{sec:planning}
\begin{table}[!t]
  \centering
  \caption{Planning success rate (\%) and efficiency. Ours and Direct (same trunk, no DCT
  head; Appendix~\ref{app:direct}): seed-42 evaluation (mean $\pm$ std over three training
  seeds; default loss); baseline rows \citep{maes2026lewm, fastlewm2026} are quoted, not
  recomputed (Appendices~\ref{app:training} and~\ref{app:sameharness}). Right: predictor
  calls per cost evaluation and per-plan speedup over LeWM, all measured in our harness
  (Appendix~\ref{app:speed}; Direct not timed). Best \textbf{bold}, second \underline{underlined}.}
  \label{tab:planning}
  \setlength{\tabcolsep}{4pt}
  \renewcommand{\arraystretch}{0.86}
  \resizebox{\linewidth}{!}{%
  \begin{tabular}{lccccc|cc}
    \toprule
    Method & Two-Room & Cube & Reacher & Push-T & Avg & Calls & Speed \\
    \midrule
    LeWM \citep{maes2026lewm}      & $87.0{\pm}4$ & $74.0{\pm}5$ & $86.0{\pm}7$ & $96.0{\pm}2.8$ & 85.8 & 5 & $1.0\times$ \\
    Fast-LeWM \citep{fastlewm2026} & $\mathbf{98.0}$ & $80.0$ & $88.0$ & $96.0$ & 90.5 & 1 & $\mathbf{4.4\times}$ \\
    Fast-LeWM + Self Consistency   & $\mathbf{98.0}$ & $\underline{82.0}$ & $90.0$ & $\mathbf{98.0}$ & $\mathbf{92.0}$ & 3 & $1.6\times$ \\
    \midrule
    Direct + Standard CEM & $90.0{\pm}0.0$ & $80.0{\pm}2.0$ & $84.0{\pm}6.9$ & $\underline{97.3}{\pm}1.2$ & 87.8 & 1 & --- \\
    Direct + Spectral CEM & $90.0{\pm}3.5$ & $80.0{\pm}2.0$ & $\underline{90.7}{\pm}3.1$ & $96.7{\pm}1.2$ & 89.4 & 1 & --- \\
    \midrule
    Ours + Standard CEM & $\underline{96.0}{\pm}0.0$ & $79.3{\pm}2.5$ & $82.0{\pm}3.3$ & $94.7{\pm}1.9$ & 88.0 & 1 & $\underline{3.6\times}$ \\
    Ours + Spectral CEM & $95.3{\pm}0.9$ & $\mathbf{82.7{\pm}2.5}$ & $\mathbf{93.3{\pm}3.4}$ & $93.3{\pm}0.9$ & \underline{91.2} & 1 & $\underline{3.6\times}$ \\
    \bottomrule
  \end{tabular}}
  \renewcommand{\arraystretch}{1.0}
\end{table}

Spectral WM is a sound drop-in (Table~\ref{tab:planning}): under the baselines'
planner (Standard CEM) it matches the LeWM predictor it replaces, and under Spectral CEM it
trails only \emph{+Self Consistency}, which rescores candidates by prefix agreement
(Appendix~\ref{app:related}). Two confounds limit the quoted rows. Spectral CEM is a planner
change that helps Fast-LeWM more than us ($+3.1$ vs.\ $+0.9$\,pp at stock cadence) and
hurts the one-shot predictors on Two-Room ($-4.0$\,pp for ours, $p{=}0.02$), so we report
it as a planner ablation (Appendix~\ref{app:spectralcem}).

The second confound is that the quoted baselines are single-seed. Rerun in one harness they
score $3$--$8$\,pp lower (ours within $\pm1.4$), and Spectral WM has the best average in
every planner $\times$ cadence block, leading Fast-LeWM at stock cadence by $+2.6$ to
$+5.3$\,pp across the two protocols of Appendix~\ref{app:sameharness}: significant pooled
(Standard CEM, $p{\le}0.004$), per environment only on Two-Room and, at $f{=}25$, Reacher.

Against Direct, the DCT head gains $+7.8$\,pp on Two-Room ($p{=}0.007$) and loses $2.5$
on Push-T ($p{=}0.01$), within seed noise elsewhere (Appendix~\ref{app:direct}).

\subsection{Efficiency}
\label{sec:efficiency}
One spectral pass replaces the $H{=}5$ sequential AR calls at $\sim$3.6$\times$ lower
per-plan cost with no loss in success
(Table~\ref{tab:planning}, right; Appendix~\ref{app:speed}). Fast-LeWM removes the
same rollout and is faster still ($4.4\times$) because it scores only the terminal prefix
latent; both baselines stay quantized to the action-block grid, which the spectral readout is
not. Fast-LeWM's +Self Consistency variant runs three predictor passes per cost
evaluation and lands at $\sim$$1.6\times$ over LeWM, so we plan $2.2\times$ faster than the
only configuration that outscores us on the quoted numbers (Appendix~\ref{app:speed}); in
one harness it adds at most $+2.8$\,pp over Fast-LeWM and loses to it under Spectral CEM
(Appendix~\ref{app:sameharness}).

\subsection{Cadence-free replanning}
\label{sec:cadence}
We deploy each predictor without retraining, replanning every $f$ raw frames
($f{\in}\{25,5,2,1\}$): grid-locked predictors (LeWM, Fast-LeWM, Direct) use their
best off-grid option (\texttt{round}: nearest grid latent; \texttt{interp}: linear between
the bracketing pair); our \texttt{fine} reads the curve at the exact deadline,
\texttt{coarse} only at the nearest grid offset. All conditions score a \emph{stationary}
deadline (a target frame fixed as the plan advances); the \texttt{stock} protocol keeps
scoring $25$ frames ahead, which costs LeWM and Fast-LeWM $8$--$64$\,pp at each
environment's worst $f{<}25$ (Appendix~\ref{app:cadence}).

\begin{figure}[t]
  \centering
  \includegraphics[width=0.74\linewidth]{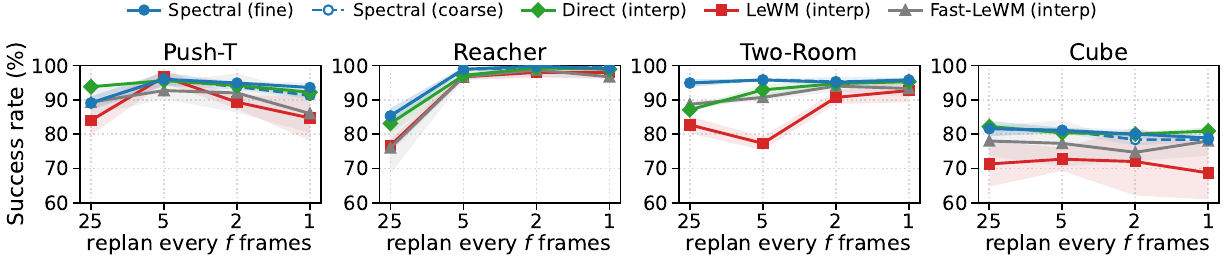}
  \caption{\textbf{Cadence-free replanning.} Success rate vs.\ replanning cadence $f$
  (Standard CEM; mean $\pm$ std, spectral and Direct over $3{\times}3$ seeds, baselines the
  released checkpoint over $3$ eval seeds; grid-locked predictors use their strongest off-grid
  strategy, \texttt{interp}; full sweep in Appendix~\ref{app:cadence}).}
  \label{fig:cadence}
\end{figure}

As replanning is refined to every frame (Figure~\ref{fig:cadence}), both one-shot heads
stay flat ($|\Delta_{5\to1}|\le2.4$\,pp for \texttt{fine}, $\le3.3$ for
\texttt{direct\_interp}); LeWM degrades off-grid on Push-T ($-12.0$\,pp) and Cube
($-4.0$), Fast-LeWM less so ($-6.7$ to $+2.7$). At $f{=}1$ we lead the strongest AR
strategy (LeWM with interpolation) by $+5.8$\,pp on average and $+10.2$ on Cube
($p{<}0.001$). The curve adds nothing measurable: \texttt{direct\_interp} ties us ($91.8$
vs.\ $91.8$), two runs of a pre-registered \texttt{fine}-vs-\texttt{coarse} test on held-out
seeds are null ($p{=}0.38$, $0.25$), and offline its off-grid latent error is $4$--$38\%$
above \texttt{direct\_interp}'s; the gain is one-shot prediction, not exact-deadline decoding
(Appendix~\ref{app:direct}).

\section{Limitations and conclusion}
\label{sec:conclusion}

\textbf{Limitations.} Spectral WM inherits its frozen encoder's representation, and on the
quoted numbers it trails Fast-LeWM + Self Consistency ($91.2$ vs.\ $92.0$;
Section~\ref{sec:efficiency}). The curve gives a native off-grid readout, not higher
success: interpolating a one-shot predictor's grid states does as well, and the $K{=}4$ curve
has $20$--$84\%$ higher on-grid latent error than Direct (Appendix~\ref{app:direct}). The
benchmarks are near saturation: $150$ episodes per cell resolve about $7$\,pp, so most
$1$--$3$\,pp margins are significant only pooled. Success counts if the goal is reached at
any frame within a 50-frame budget (goal 25 frames ahead), so a strictly time-critical task
could separate readouts that these benchmarks cannot.

\textbf{Conclusion.} Predicting latent dynamics as a spectral curve gives a single trained
predictor a native readout at any cadence, at identical cost, where autoregressive and
parallel-prefix predictors need a rollout or an off-grid heuristic; it adds no success beyond
one-shot prediction with interpolation. The natural next step is a spectral readout on a
Fast-LeWM backbone.

\begin{ack}
This work was funded by the Amazon Generative AI Innovation Center. We thank
Vidya Sagar Ravipati, Anila Joshi and Taimur Rashid for their support and
leadership. All authors are employees of Amazon Web Services; the authors declare
no other competing interests.
\end{ack}

\bibliographystyle{plainnat}
{\small
\bibliography{references}
}

\appendix

\FloatBarrier
\section{Extended related work}
\label{app:related}

\paragraph{Latent-space world models and planning.}
A growing line of work learns dynamics in a representation space rather than in
pixels, then plans by imagining latent futures. Joint-Embedding Predictive
Architectures predict the representation of masked or future content instead of
reconstructing it \citep{lecun2022path, assran2023ijepa}, and video-scale variants
extend this to understanding, prediction, and robot planning
\citep{assran2025vjepa2}. Model-based systems such as DreamerV3
\citep{hafner2023dreamerv3} and TD-MPC2 \citep{hansen2024tdmpc2} learn compact latent
dynamics and optimize action trajectories inside the learned model, and DINO-WM
\citep{zhou2025dinowm} plans directly on pre-trained visual features. LeWM
\citep{maes2026lewm}, the model we build on, is a compact end-to-end JEPA that plans
competitively while being far cheaper than foundation-scale world models. Spectral WM
inherits this latent-planning setting, reusing a frozen JEPA-style encoder and planning
via sampling-based CEM, but differs in \emph{how} the dynamics are rolled out: it
replaces the autoregressive rollout with a single spectral readout.

\paragraph{Non-autoregressive and chunked prediction.}
Predicting a sequence in parallel rather than token-by-token is well studied in
language, where it trades a small quality cost for large latency gains
\citep{gu2018nonautoregressive}. In sequential decision making, Diffusion Forcing
\citep{chen2024diffusionforcing} unifies next-token prediction with full-sequence
diffusion for variable-horizon generation; DREAM-Chunk \citep{chen2026dreamchunk}
scores candidate action chunks with a lightweight latent world model; and LaWAM
\citep{chen2026lawam} predicts compact visual subgoals. Spectral WM is
non-autoregressive in the same spirit, but parameterizes the chunk as a small set of
temporal frequency coefficients rather than raw future states, which makes the retained
coefficient count $K$ an explicit fidelity dial and, crucially, off-grid decoding
explicit.

\paragraph{Fast-LeWM: removing the rollout without removing the grid.}
Our strongest baseline attacks the same autoregressive bottleneck from the opposite
side. Rather than composing $H$ local one-step transitions, Fast-LeWM
\citep{fastlewm2026} makes the \emph{action prefix} its unit of prediction, encoding
prefixes as per-horizon tokens and predicting all corresponding latents in parallel
from the observed anchor latent, removing the sequential chain and the error
compounding along it; an optional \emph{self-consistency} variant further scores
candidates by the agreement of two prefix decompositions of the same terminal latent,
adding $\beta\lVert\hat{z}-\tilde{z}\rVert^2$ to the goal cost, where $\hat{z}$ is the
terminal latent of the length-$H$ prefix and $\tilde{z}$ re-predicts the remainder from
an intermediate latent (their $\beta{=}1$, split $[2,3]$ over the five blocks). It is a
scoring-time term on the same checkpoint, so it needs no retraining, but it is not free at
planning time and they report no timing for it; we measure that cost in
Appendix~\ref{app:speed}. We quote
their reported $85.8 \to 90.5$ average success ($92.0$ with self-consistency,
Table~\ref{tab:planning}). Because the prefix is one action block, however, their
latents land on LeWM's five boundaries, leaving off-grid replanning to interpolation:
legitimate, since dense prefix supervision hands them every block-end latent, and
strong (Section~\ref{sec:cadence}), but never a latent strictly inside a block.

\paragraph{Temporal abstraction and multi-timescale world models.}
Temporal granularity has been treated as an explicit world-model axis through multiple
\emph{discrete} scales: Multi Time Scale World Models \citep{shaj2023multi} and
hierarchical latent planners \citep{zhang2026hierarchical} maintain several fixed
timescales. Spectral WM instead makes temporal resolution continuous through the
readout: one canonical-basis coefficient set decodes at any raw-frame offset, so the
deployed resolution is a property of the inverse transform rather than of the
architecture.

\paragraph{Frequency-domain representations.}
Operating in a spectral basis is a classic tool for efficiency and structure. Fourier
Neural Operators parameterize kernels in Fourier space and generalize across
resolutions \citep{li2021fno}; FNet replaces attention with Fourier mixing
\citep{leethorp2022fnet}; and frequency-domain methods have been applied to video
prediction \citep{farazi2019fdtn}. Closest in motivation, frequency-domain
\emph{action} representations have proven effective for robot policies: FAST
\citep{pertsch2025fast} tokenizes actions via DCT, FreqPolicy \citep{zhong2025freqpolicy}
generates them coarse-to-fine in frequency, diffusion policy learns action sequences via
diffusion \citep{chi2023diffusionpolicy}, and spectral decomposition structures
hierarchical policies \citep{cao2026hierarchical}; colored-noise sampling brings the
same low-frequency bias into CEM action search \citep{pinneri2020icem}. These methods
place spectral structure on the \emph{action/policy} side. Spectral WM instead applies
a temporal DCT along the \emph{time} axis of the latent \emph{state} trajectory.

\paragraph{Koopman operator methods.}
Koopman operator theory lifts nonlinear dynamics into a space where evolution is
linear \citep{brunton2022koopman}, and recent robotics work uses it for efficient
trajectory generation and control \citep{caldarelli2026koopmancloth,
zheng2026koopmanDistill, yao2026koopmanflow}. Spectral WM shares the spirit of
linearizing temporal evolution for cheaper rollouts, but works in a fixed cosine basis
and truncates it as an explicit fidelity dial rather than learning an operator; fusing
the two is a natural future direction.

\paragraph{Continuous-time latent dynamics.}
The other route to an off-grid readout is to model dynamics in continuous time: neural
ODEs integrate a learned vector field to any query time \citep{chen2018neuralode}, and
latent ODEs were introduced precisely for observations that do not land on a fixed
grid \citep{rubanova2019latentode}. That is strictly more expressive than a truncated
fixed basis, but it puts a numerical solver inside the CEM inner loop, where cost grows
with the number of query times and as the step size shrinks, the opposite of what a planner
sampling hundreds of candidates per iteration wants. We trade the expressiveness for a
closed-form readout costing $K$ multiply-adds per query, independent of the offset;
learning the basis, or finding a solver-free continuous-time map, is a natural next
step. Concurrent work instead keeps a \emph{discrete} output grid: Fast-LeWM quantizes
to action-block boundaries and SD-JEPA \citep{sdjepa2026} restructures the latent
space, so both are orthogonal to, and composable with, our readout.

\FloatBarrier
\section{Spectral WM training algorithm}
\label{app:algorithm}
Algorithm~\ref{alg:spectralwm} states the two-stage procedure: Stage~1 caches latents
from the frozen encoder, Stage~2 trains only $f_\theta$. The three objectives differ
only in the resolution set $\mathcal{R}$ and whether reconstruction is summed over
coefficient truncations. The frozen encoder means Spectral WM needs no anti-collapse
term, unlike LeWM's end-to-end SIGReg regularizer \citep{maes2026lewm}.

\begin{algorithm}[h]
\caption{Spectral WM training (two-stage; frozen encoder)}
\label{alg:spectralwm}
\begin{algorithmic}[1]
\Require frozen encoder $\mathrm{enc}$; canonical length $N{=}25$; retained
  coefficients $K{=}4$; frequency weights $w=(3,2,1.5,1)$; budget weights
  $\beta=(2,1.5,1.2,1)$; resolution set $\mathcal{R}$
  (\textsc{default}/\textsc{AK}: $\{5\}$; \textsc{MR}: $\{5,12,25\}$);
  end-of-block index sets $\mathcal{I}_r$
\Statex \textbf{Stage 1: cache latents}
\For{each episode}
  \State encode every frame $o_t \mapsto z_t = \mathrm{enc}(o_t)$ and cache
\EndFor
\Statex \textbf{Stage 2: train predictor $f_\theta$}
\For{each step}
  \State sample $(z_t,\, a_{1:H},\, z^\star_{0:N-1})$ from cached latents
  \State $C^\star \gets [\,\mathrm{DCT}_N(z^\star)\,]_{0:K-1}$
  \State $\hat{C} \gets f_\theta(z_t, a_{1:H}) \in \mathbb{R}^{K\times 192}$
    \Comment{one forward pass}
  \State $\mathcal{L}_{\mathrm{coef}} \gets \frac{1}{K}\sum_{k=0}^{K-1} w_k\,\|\hat{C}_k - C^\star_k\|^2$
  \State $\mathcal{L}_{\mathrm{recon}} \gets 0$
  \If{\textsc{adaptive-}$K$}
    \For{$k = 1$ to $K$}
      \State $\hat{z}^{(k)} \gets \mathrm{IDCT}_N(\mathrm{pad}_N(\hat{C}_{0:k-1}))$
      \For{$r \in \mathcal{R}$}
        \State $\mathcal{L}_{\mathrm{recon}} \mathrel{+}= \beta_k\,
          \frac{1}{|\mathcal{I}_r|}\sum_{n\in\mathcal{I}_r}\|\hat{z}^{(k)}_n - z^\star_n\|^2$
      \EndFor
    \EndFor
    \State $\mathcal{L}_{\mathrm{recon}} \mathrel{/}= (K\,|\mathcal{R}|)$
  \Else
    \State $\hat{z} \gets \mathrm{IDCT}_N(\mathrm{pad}_N(\hat{C}))$
    \For{$r \in \mathcal{R}$}
      \State $\mathcal{L}_{\mathrm{recon}} \mathrel{+}=
        \frac{1}{|\mathcal{I}_r|}\sum_{n\in\mathcal{I}_r}\|\hat{z}_n - z^\star_n\|^2$
    \EndFor
    \State $\mathcal{L}_{\mathrm{recon}} \mathrel{/}= |\mathcal{R}|$
  \EndIf
  \State $\mathcal{L} \gets \mathcal{L}_{\mathrm{coef}} + \mathcal{L}_{\mathrm{recon}}$;
    \; update $\theta$ with AdamW (grad-clip $1.0$)
\EndFor
\end{algorithmic}
\end{algorithm}

\begin{figure}[h]
  \centering
  \includegraphics[width=\linewidth]{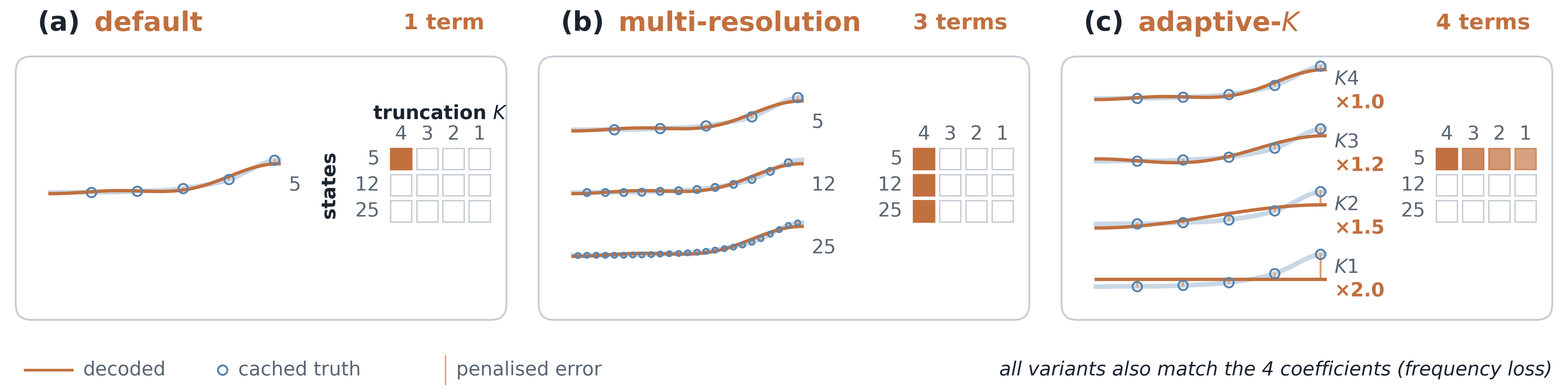}
  \caption{\textbf{The three reconstruction objectives.} All variants share the
    frequency-weighted coefficient loss $\mathcal{L}_{\mathrm{coef}}$ on the four
    predicted DCT coefficients; they differ in which decoded states the
    reconstruction term $\mathcal{L}_{\mathrm{recon}}$ supervises.
    \textbf{Default} decodes once at the 5-state training grid.
    \textbf{Multi-resolution} reconstructs the same coefficients at 5, 12, and 25
    states. \textbf{Adaptive-$K$} is a nested (Matryoshka) loss over coefficient
    truncations $K{=}1{\dots}4$, weighted toward low $K$ ($\beta=2.0,1.5,1.2,1.0$).}
  \label{fig:lossvariants}
\end{figure}

\FloatBarrier
\section{Training and evaluation details}
\label{app:training}

\paragraph{Encoder and latents.} We reuse the frozen LeWM \citep{maes2026lewm} ViT-Tiny
encoder + MLP projector per environment (released \texttt{quentinll/lewm-*} checkpoints),
mapping a $3{\times}224{\times}224$ RGB frame to $z_t \in \mathbb{R}^{192}$. Latents are
cached once; the encoder is never updated.

\paragraph{Predictor architecture.} The predictor $f_\theta$ is a causal Transformer:
6 layers, 16 heads, hidden width $d{=}192$, feed-forward width 2048,
$\approx$10.1M parameters. Its input is the current latent plus $H{=}5$ action tokens
(each 10-D, packing five raw 2-D actions inside a frameskip-5 window) as 6 tokens with
learned positional embeddings; it reads out $K{=}4$ temporal DCT coefficients (each
192-D) from the final position.

\paragraph{Basis and indexing.} Canonical length $N{=}25$; DCT/IDCT are orthonormal
Type-II along time. Output states use end-of-block indices $\mathcal{I}_r$ (e.g.\
$\mathcal{I}_5=\{4,9,14,19,24\}$), i.e.\ $\lfloor r'N/r\rfloor{-}1$ for
$r'{=}1{\dots}r$, in both the reconstruction loss and all deployment decodes.

\paragraph{Optimization.} AdamW (lr $5{\times}10^{-5}$, weight decay $10^{-3}$),
gradient clipping at $1.0$, 5-epoch linear warmup then cosine decay, batch size 128,
100 epochs. Loss weights: frequency weights $w=(3.0,2.0,1.5,1.0)$ on $F_0{:}F_3$;
adaptive-$K$ budget weights $\beta=(2.0,1.5,1.2,1.0)$ for $K{=}(1,2,3,4)$. The reported
adaptive-$K$ variant is single-resolution ($\mathcal{R}=\{5\}$); multi-resolution uses
$\mathcal{R}=\{5,12,25\}$.

\paragraph{Planning.} We use LeWM's official evaluation pipeline and CEM planner: 300
samples, 30 iterations, top-30 elites, variance 1.0, horizon / receding-horizon /
action-block all 5. Predictors are trained at $K{=}4$ and, unless noted, evaluated at
$K{=}4$.

\paragraph{Protocol and seeds.} We train three models per environment and evaluate each on
three eval seeds (Table~\ref{tab:envs}). We write a protocol as
$(n_{\mathrm{model}}{\times}n_{\mathrm{eval}})$, and every table and figure states which
one it uses. \emph{Main-body success} (Table~\ref{tab:planning}, our rows) is
$(3{\times}1)$: following LeWM's canonical single-seed protocol we report eval seed 42
only, as a mean $\pm$ std over the three trained models. \emph{Cadence results for our
conditions} (Table~\ref{tab:cadence_all}) are $(3{\times}3)$, all nine runs pooled, since
the claim there is about robustness under deployment and should not rest on a single eval
seed; the Direct control uses the same $(3{\times}3)$ protocol there. \emph{Cadence
baselines} are $(1{\times}3)$: there is one released checkpoint and no model of ours to
retrain, so their spread reflects eval-seed variation only; they \emph{are} recomputed,
since off-grid scoring is not part of either published protocol. For $(3{\times}3)$ rows the
$\pm$ is the std across the three training-seed means; for $(1{\times}3)$ rows it is the std
across eval seeds. \emph{Main-body baselines} (LeWM, Fast-LeWM) are quoted, not recomputed,
on the sources' own lighter protocol; the LeWM std is from \citet{maes2026lewm} (Push-T from
their table, the others from their figure), and the Fast-LeWM authors report none. The
\emph{same-harness} comparison (Appendix~\ref{app:sameharness}) reruns the quoted baselines
from their released checkpoints under the cadence protocol. Cube is rendered with OSMesa and
Reacher with EGL throughout. Because our main-body and cadence protocols differ in
$n_{\mathrm{eval}}$, the $f{=}25$ column of Table~\ref{tab:cadence_all} sits below the
corresponding Table~\ref{tab:planning} entry even though both apply the same episode filter.

\paragraph{Evaluation-goal fix.} All our numbers use \texttt{stable-worldmodel} 0.1.1.
Versions $\le$0.0.6 had an off-by-one that placed the evaluation goal one frame early; it
was fixed upstream in March 2026 (\texttt{galilai-group/stable-worldmodel} PR~\#156, commit
\texttt{9175f7f}, first in release 0.1.0). The published LeWM and Fast-LeWM numbers predate
the fix and the Fast-LeWM repository pins 0.0.6, so every baseline number in this paper other
than the quoted rows of Table~\ref{tab:planning} is recomputed from the released checkpoints
in our harness. Reverting the fix there moves the released baselines by $+0.7$ to
$+6.7$\,pp at stock cadence (8 of 8 cells up) and our predictors by at most $1.4$\,pp
(Table~\ref{tab:sameharness_prefix}); where this paper gives a range for a baseline
comparison, its ends are with and without the fix.

\paragraph{Statistics.} Paired comparisons are exact two-sided sign tests on per-episode
outcomes over the same $150$ episodes (W/L counts the episodes only one arm solved). Where a
$(3{\times}3)$ arm is compared with a $(1{\times}3)$ baseline, pooling all nine runs would
count each baseline episode three times; we therefore either pair our median training seed
$(1{\times}3)$ against the baseline (Appendix~\ref{app:sameharness}) or report a
conservative $p$ that corrects for the threefold counting (Table~\ref{tab:cadence_all}).
Seed-level Welch $t$-tests ($n{=}3$ vs.\ $n{=}3$) are used where both arms have three
training seeds (Appendix~\ref{app:direct}). Fast-LeWM uses its own encoder, so only its
success rates and ranking metrics are comparable with the LeWM-encoder rows.

\begin{table}[h]
  \centering
  \caption{Per-environment evaluation settings. Encoders are the released
  \texttt{quentinll/lewm-*} (or \texttt{lewm-cube}) frozen ViT-Tiny checkpoints.}
  \label{tab:envs}
  \small
  \setlength{\tabcolsep}{3.5pt}
  \begin{tabular}{lcccl}
    \toprule
    Environment & \# episodes & train seeds & eval seeds & Success criterion \\
    \midrule
    Push-T       & 50  & 101,202,3072 & 42,123,456 & coverage $>95\%$ (min\_start=10, deterministic) \\
    Reacher      & 50  & 7,42,3072    & 42,123,456 & qpos match $<0.05$\,rad \\
    Two-Room     & 50  & 101,202,3072 & 42,123,456 & $\lVert$agent$-$goal$\rVert < 16$\,px \\
    OGBench-Cube & 50  & 101,202,3072 & 42,123,456 & env termination (\texttt{terminate\_at\_goal}) \\
    \bottomrule
  \end{tabular}
\end{table}

\FloatBarrier
\section{Latent spectral compactness}
\label{app:energy}
\begin{figure}[h]
  \centering
  \includegraphics[width=\linewidth]{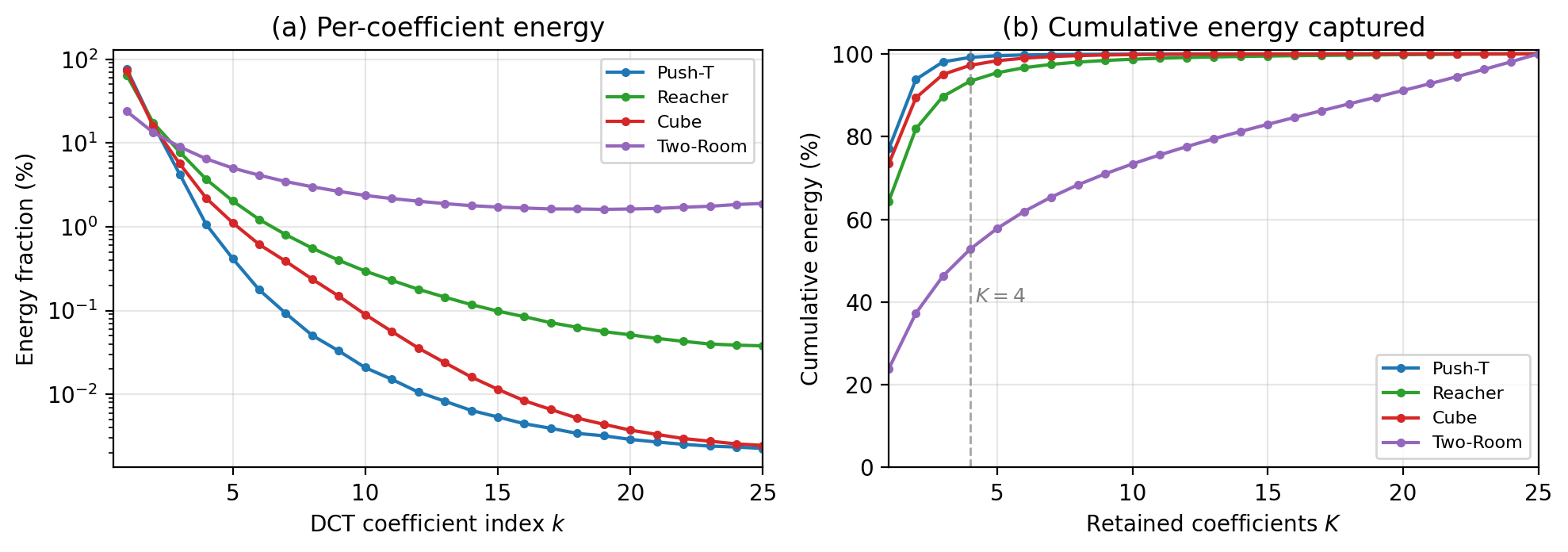}
  \caption{\textbf{Latent trajectories are spectrally compact.} Temporal DCT energy
    of $8{,}000$ real $25$-frame LeWM-latent windows per environment.
    \textbf{(a)} Per-coefficient energy fraction (log scale): energy concentrates in
    the lowest few frequencies and decays fast.
    \textbf{(b)} Cumulative energy vs.\ retained coefficients $K$; the dashed line
    marks the $K{=}4$ we use. Four coefficients capture $93$--$99\%$ of the energy on
    Push-T, Cube, and Reacher, justifying the truncation; Two-Room is the spectral
    outlier ($\sim$$53\%$), yet it is where the spectral head gains most over the Direct
    control (Appendix~\ref{app:direct}), so retained energy does not predict planning
    success.}
  \label{fig:energy}
\end{figure}

Figure~\ref{fig:energy} reports the DCT energy retained by the first $K$ coefficients
over $8{,}000$ real $25$-frame latent windows per environment (a Parseval accounting: the
variance a $K$-coefficient reconstruction preserves), justifying the $K{=}4$ truncation.

\FloatBarrier
\section{Planning-speed benchmark}
\label{app:speed}
Table~\ref{tab:planning} (right block) summarizes the per-plan speedup; here we give the
raw timings and protocol behind it. We time only the CEM optimization loop
(\texttt{plan\_standard}); the ViT encoder and projector run once per plan, outside the
timer, so the measurement isolates predictor forward passes, action encoding, the
criterion, and CEM logistics. All runs use an NVIDIA A10G with
\texttt{torch.inference\_mode()} and no \texttt{torch.compile}, and the LeWM CEM
configuration ($300$ samples, $30$ iterations, top-$30$ elites, $\mathrm{var\_scale}{=}1$),
averaged over 3 seeds $\times$ 50 episodes. Fast-LeWM's $\sim$4.4$\times$ over LeWM
(Table~\ref{tab:speed}) does not come from a smaller search: its released eval configs set
\texttt{horizon}${=}1$ with \texttt{action\_num\_blocks}${=}5$ and
\texttt{action\_block\_size}${=}5$, so CEM optimizes the same $50$ packed action
parameters as LeWM and Spectral WM. It comes from replacing LeWM's five sequential
transition calls with a single parallel pass over action-prefix tokens
\citep{fastlewm2026}, and from what the planner then reads: the method predicts the
latents reached after \emph{all} prefixes in parallel, but scores only the terminal one
($+25$ frames), so the cost function touches one state where LeWM's and ours touch five.
We note this explicitly because it bounds our own claim: the intermediate block-end
latents Fast-LeWM already computes are what make its \texttt{round}/\texttt{interp}
conditions possible in Table~\ref{tab:cadence_all}, so its readout is not
final-state-only by construction. What it does lack is \emph{sub-block} resolution: the
action prefix is its unit of prediction, so it has no latent strictly between block
boundaries, whereas Spectral WM's canonical $N{=}25$ basis decodes at any raw frame. The
gains are orthogonal: a spectral readout could sit on a Fast-LeWM-style backbone. Our
$4.4\times$ is measured in our harness over the CEM optimization loop; \citet{fastlewm2026}
report a $3.9\times$ reduction in dynamics-module time and $48\%$ on full CEM solve time,
so scope matters when comparing the two figures.

\paragraph{Why $3.6\times$ and not $5\times$.} LeWM issues five sequential predictor calls
per candidate evaluation and Spectral WM issues one, which would naively predict $5\times$.
Two measured terms account for the gap. First, one spectral pass is $1.36\times$ wider than
a LeWM step ($6.60$ vs.\ $4.86$\,ms): it attends over all six tokens $[z_t, a_{1:5}]$ in a
single causal sequence, where LeWM's per-step attention runs over a history-truncated
context of at most three. Isolating model time from the shared solver leaves $3.68\times$
against the $5.00\times$ pass count. Second, the CEM skeleton, sampling $300$ candidates
plus \texttt{topk} and the elite refit over $30$ iterations, costs $4.73$\,ms in both arms,
which is $0.6\%$ of LeWM's per-plan budget but $2.3\%$ of ours, and does not scale. The two
together take $5.00\times$ to $3.68\times$ to the $3.62\times$ measured end to end: the
spectral predictor trades five narrow passes for one wide one, and the wide one is not free.
The inverse transform is nearly free by comparison: zero-padding $K{=}4$ coefficients to the
canonical $N{=}25$ basis, transforming, and subsampling at end-of-block indices costs
$0.238$ of the $6.60$\,ms per iteration, about $4\%$. Because the head always emits its full
coefficient budget and the transform always runs at $N{=}25$, $K{=}3$ and $K{=}4$ time
identically: $K$ is an accuracy dial, not a speed dial.

\paragraph{Why +Self Consistency is slower.} Enabling the consistency term makes every CEM
cost evaluation run \emph{three} action-encoder and predictor passes instead of one: the
direct rollout still produces $\hat{z}$, and $\tilde{z}$ requires a second, two-stage
rollout of the same action sequence over the $[2,3]$ split. Because the harness hoists
encoding out of the timed region, per-plan cost is $\sim$$97\%$ model forward work (the CEM
skeleton, sampling $300$ candidates plus \texttt{topk}, elite refit and $30$ iterations,
is $4.43$ of $149$\,ms), so the tripling passes almost undamped into wall clock: a
$2.83\times$ per-plan slowdown against a $3.00\times$ forward-pass count, the $5\%$
shortfall being that the two extra passes consume $2$- and $3$-block action-token
sequences rather than $5$. Instrumented ViT-encoder counts are $0$ inside the cost path for
both arms, so encoding contributes nothing to either. The speedup over LeWM therefore falls
from $4.68\times$ to $1.65\times$ within that run, flat at $1.63$--$1.66\times$ across the
four environments, as expected of a cost that is architectural rather than
environment-dependent; referred instead to the $4.41\times$ of Table~\ref{tab:speed} it is
$1.56\times$, so $\sim$$1.6\times$ is the reference-independent figure and is what
Table~\ref{tab:planning} reports. Two caveats bound this in the baseline's favor. Roughly a
third of the overhead is recoverable: the stage-one prefix encode is bit-identical to the
direct dense pass read at $k{=}2$ (max.\ absolute difference $0$), so $\tilde{z}$'s
intermediate anchor is already computed by the direct rollout and could be read off rather
than recomputed, taking the variant from three passes to two and projecting to
$\sim$$2.5\times$ over LeWM. And the cost is independent of $\beta$, since the same passes
execute for any $\beta \neq 0$, so the timing generalizes across $\beta$ even though we ran
only $\beta{=}1$. Success rate is not measured in this benchmark, so these are timing
figures only; we quote the published success numbers unchanged.

\begin{table}[h]
  \centering
  \caption{Per-plan planning time (CEM optimization loop only; encoder run once
  outside the timer). NVIDIA A10G, \texttt{torch.inference\_mode()}, no
  \texttt{torch.compile}; CEM $300$ samples $\times$ $30$ iterations, top-$30$ elites.
  3 \emph{eval} seeds $\times$ 50 episodes per environment on a single training seed
  (seed $3072$ for the Spectral WM block), so the spread is over eval seeds and is not a
  training-seed estimate, unlike the success rows of Table~\ref{tab:planning}; timing only,
  so success rate is not measured here. The \mbox{+Self Consistency} block is our
  measurement ($\beta{=}1$, split $[2,3]$), not a quoted figure: \citet{fastlewm2026}
  report no timing for that variant. Its \mbox{vs.\ LeWM} ratios are same-run
  ($276$--$291$ timed plans per cell, SC spread $\pm7.0$--$10.2$\,ms, LeWM $\pm0.3$\,ms);
  the LeWM reference in that run was $734.1$--$735.2$\,ms, matching column~2, but its
  plain Fast-LeWM arm read $156$--$158$\,ms, so we do not form cross-run
  \mbox{SC-vs-Fast-LeWM} ratios from these two columns.}
  \label{tab:speed}
  \small
  \setlength{\tabcolsep}{4pt}
  \resizebox{\linewidth}{!}{%
  \begin{tabular}{lccccccc}
    \toprule
    & & \multicolumn{2}{c}{Fast-LeWM} & \multicolumn{2}{c}{\;+ Self Consistency}
      & \multicolumn{2}{c}{\;Spectral WM (ours)} \\
    \cmidrule(lr){3-4} \cmidrule(lr){5-6} \cmidrule(lr){7-8}
    Environment & LeWM (ms/plan) & ms/plan & vs.\ LeWM & ms/plan & vs.\ LeWM & ms/plan & vs.\ LeWM \\
    \midrule
    Push-T   & 734.1 & 165.1 & 4.45$\times$ & 451.7 & 1.63$\times$ & 202.5 & 3.63$\times$ \\
    Reacher  & 734.5 & 165.4 & 4.44$\times$ & 447.7 & 1.64$\times$ & 203.0 & 3.61$\times$ \\
    Two-Room & 734.1 & 167.7 & 4.38$\times$ & 442.0 & 1.66$\times$ & 202.0 & 3.64$\times$ \\
    Cube     & 732.8 & 167.4 & 4.38$\times$ & 444.6 & 1.65$\times$ & 203.4 & 3.61$\times$ \\
    \midrule
    Average  &       &       & 4.41$\times$ &       & 1.65$\times$ &       & 3.62$\times$ \\
    \bottomrule
  \end{tabular}}
\end{table}

\FloatBarrier
\section{No-DCT one-shot control (Direct)}
\label{app:direct}
To separate the spectral representation from one-shot prediction, \emph{Direct} keeps the
identical trunk (same encoder, transformer, parameter count) but its head emits the five
future latents directly ($5{\times}192$) instead of $K$ DCT coefficients, so its forward
cost equals ours up to the head. Its native readout is defined only at the five
training-grid offsets; off-grid it rounds to the nearest grid latent
(\texttt{direct\_round}) or linearly interpolates between the two bracketing grid latents
(\texttt{direct\_interp}), the two strategies we also supply to LeWM and Fast-LeWM
(Appendix~\ref{app:cadence}). Table~\ref{tab:direct} gives the stock-protocol comparison
$(3{\times}1)$ and Table~\ref{tab:direct_ours} the same-harness $(3{\times}3)$ comparison
with seed-level tests. The DCT head changes planning success in both directions: it gains
$+7.4$ to $+8.2$\,pp on Two-Room in three of four blocks ($p\le0.008$), loses $2.5$\,pp on
Push-T at stock cadence under Standard CEM ($p{=}0.012$), and is within seed noise on Cube
and Reacher; averaged over environments it is worth $+1.1$ to $+1.7$\,pp on-grid. Two-Room, the
environment with the least spectrally compact latents (Appendix~\ref{app:energy}), is thus
where the spectral head gains most over the same trunk with a direct head.

\paragraph{Offline off-grid latent error.} Table~\ref{tab:offline} measures the readout's
accuracy directly: for $3{,}000$ random $25$-frame windows per environment, each
predictor is called once from the anchor latent, as inside CEM, and read at all $25$ offsets;
\emph{on-grid} averages the five block-end offsets and \emph{off-grid} the other twenty.
Cost-space error is the error in the CEM cost $\lVert\hat z - z_g\rVert^2$; Spearman $\rho$
ranks predicted against true costs over candidate windows, which is what the planner
consumes; slope is the least-squares slope of MSE against offset, our measure of error
compounding. Our pre-registered rule for the readout claim required the spectral curve to
beat \texttt{direct\_interp} on off-grid MSE and cost-space error on at least three
environments. It has higher off-grid MSE on all four ($+4$ to $+38\%$) and higher
cost-space error on three; its on-grid MSE is also higher ($+20$ to $+84\%$), the price of
the $K{=}4$ truncation, and its worst off-grid error is at $n{=}1$, the first frame after
the anchor, on every environment. Autoregressive error compounding is real but uneven:
LeWM's slope is $5.4\times$ Direct's on Push-T and $3.0\times$ on Cube, close to Direct's on
Reacher, and smaller on Two-Room; the spectral curve's own error grows $2.4$--$3.7\times$
faster than Direct's on Push-T and Cube, so on those two environments it is Direct, not the
spectral curve, whose error grows least across the horizon. Latent error does not predict
planning success: LeWM has the lowest cost-space error on every environment and the worst
every-frame success, whereas $\rho$ orders the methods the way success does. No held-out
split exists for these environments, so all windows are in-distribution for every model.

\begin{table}[h]
  \centering
  \caption{Direct (no-DCT one-shot) planning success \% vs.\ our spectral predictor.
  Protocol $(3{\times}1)$, as Table~\ref{tab:planning}.}
  \label{tab:direct}
  \small
  \setlength{\tabcolsep}{5pt}
  \begin{tabular}{lccccc}
    \toprule
    Method & Two-Room & Cube & Reacher & Push-T & Avg \\
    \midrule
    Direct + Standard CEM & $90.0{\pm}0.0$ & $80.0{\pm}2.0$ & $84.0{\pm}6.9$ & $97.3{\pm}1.2$ & 87.8 \\
    Direct + Spectral CEM & $90.0{\pm}3.5$ & $80.0{\pm}2.0$ & $90.7{\pm}3.1$ & $96.7{\pm}1.2$ & 89.4 \\
    \midrule
    Ours + Standard CEM   & $96.0{\pm}0.0$ & $79.3{\pm}2.5$ & $82.0{\pm}3.3$ & $94.7{\pm}1.9$ & 88.0 \\
    Ours + Spectral CEM   & $95.3{\pm}0.9$ & $82.7{\pm}2.5$ & $93.3{\pm}3.4$ & $93.3{\pm}0.9$ & 91.2 \\
    \bottomrule
  \end{tabular}
\end{table}

\begin{table}[h]
  \centering
  \caption{Direct vs.\ ours in one harness, protocol $(3{\times}3)$ (mean $\pm$ std across
  training seeds), with the difference Ours$-$Direct in pp and a seed-level Welch $t$-test
  ($n{=}3$ vs.\ $n{=}3$). $p<0.05$ in \textbf{bold}.}
  \label{tab:direct_ours}
  \small
  \setlength{\tabcolsep}{4pt}
  \begin{tabular}{llccccc}
    \toprule
    Block & Row & Two-Room & Cube & Reacher & Push-T & Avg \\
    \midrule
    \multirow{3}{*}{$f{=}25$, Std CEM}
      & Direct & $87.1{\pm}0.3$ & $82.2{\pm}0.6$ & $83.1{\pm}3.1$ & $93.8{\pm}0.6$ & 86.5 \\
      & Ours   & $94.9{\pm}1.1$ & $81.6{\pm}2.2$ & $85.3{\pm}2.2$ & $91.3{\pm}0.5$ & 88.3 \\
      & $\Delta$ ($p$) & $\mathbf{+7.8}$ (0.007) & $-0.6$ (0.71) & $+2.2$ (0.46) & $\mathbf{-2.5}$ (0.012) & $+1.7$ \\
    \midrule
    \multirow{3}{*}{$f{=}25$, Spec CEM}
      & Direct & $82.7{\pm}1.1$ & $85.6{\pm}1.9$ & $91.1{\pm}0.8$ & $93.1{\pm}1.1$ & 88.1 \\
      & Ours   & $90.9{\pm}0.6$ & $83.6{\pm}0.3$ & $90.4{\pm}0.6$ & $91.8{\pm}0.6$ & 89.2 \\
      & $\Delta$ ($p$) & $\mathbf{+8.2}$ (0.002) & $-2.0$ (0.27) & $-0.7$ (0.40) & $-1.3$ (0.23) & $+1.1$ \\
    \midrule
    \multirow{3}{*}{$f{=}5$, Std CEM}
      & Direct & $92.9{\pm}1.7$ & $80.4{\pm}0.6$ & $97.1{\pm}1.3$ & $95.6{\pm}0.3$ & 91.5 \\
      & Ours   & $95.8{\pm}0.3$ & $81.1{\pm}0.8$ & $98.9{\pm}0.6$ & $95.6{\pm}1.1$ & 92.8 \\
      & $\Delta$ ($p$) & $+2.9$ (0.13) & $+0.7$ (0.40) & $+1.8$ (0.18) & $+0.0$ (1.00) & $+1.3$ \\
    \midrule
    \multirow{3}{*}{$f{=}5$, Spec CEM}
      & Direct & $86.4{\pm}1.1$ & $84.9{\pm}1.4$ & $98.4{\pm}1.1$ & $96.0{\pm}0.9$ & 91.4 \\
      & Ours   & $93.8{\pm}0.3$ & $81.1{\pm}1.4$ & $99.6{\pm}0.3$ & $96.7{\pm}0.5$ & 92.8 \\
      & $\Delta$ ($p$) & $\mathbf{+7.4}$ (0.008) & $-3.8$ (0.054) & $+1.2$ (0.29) & $+0.7$ (0.42) & $+1.4$ \\
    \bottomrule
  \end{tabular}
\end{table}

\begin{table}[h]
  \centering
  \caption{Offline readout error against real encoder latents, $3{,}000$ random windows per
  environment, offsets $n{=}1,\dots,25$. Lower is better except $\rho$. Percentages are
  relative to \texttt{direct\_interp}. Direct and spectral rows are means over three
  training seeds (seed stds $\le0.001$, omitted); LeWM and Fast-LeWM are the released
  checkpoints. Fast-LeWM has its own latent space, so only its $\rho$ is comparable.}
  \label{tab:offline}
  \small
  \setlength{\tabcolsep}{4pt}
  \resizebox{\linewidth}{!}{%
  \begin{tabular}{llcccc}
    \toprule
    Metric & Readout & Two-Room & Cube & Reacher & Push-T \\
    \midrule
    \multirow{2}{*}{MSE on-grid}
      & \texttt{direct\_interp} & 0.1082 & 0.0429 & 0.1155 & 0.0303 \\
      & \texttt{spectral\_fine} & 0.1994 ($+84\%$) & 0.0537 ($+25\%$) & 0.1385 ($+20\%$) & 0.0399 ($+32\%$) \\
    \midrule
    \multirow{3}{*}{MSE off-grid}
      & \texttt{direct\_interp} & 0.7626 & 0.0525 & 0.1637 & 0.0275 \\
      & \texttt{spectral\_fine} & 0.7965 ($+4\%$) & 0.0727 ($+38\%$) & 0.1910 ($+17\%$) & 0.0351 ($+28\%$) \\
      & \texttt{lewm\_interp}   & 0.8199 ($+8\%$) & 0.0420 ($-20\%$) & 0.1599 ($-2\%$) & 0.0328 ($+19\%$) \\
    \midrule
    \multirow{3}{*}{Cost-space error off-grid}
      & \texttt{direct\_interp} & 0.2839 & 0.1409 & 0.2502 & 0.1005 \\
      & \texttt{spectral\_fine} & 0.3145 ($+11\%$) & 0.1387 ($-2\%$) & 0.2540 ($+2\%$) & 0.1039 ($+3\%$) \\
      & \texttt{lewm\_interp}   & 0.2582 ($-9\%$) & 0.1062 ($-25\%$) & 0.2402 ($-4\%$) & 0.0961 ($-4\%$) \\
    \midrule
    \multirow{4}{*}{Spearman $\rho$ off-grid ($\uparrow$)}
      & \texttt{direct\_interp}   & 0.672 & 0.928 & 0.767 & 0.916 \\
      & \texttt{spectral\_fine}   & 0.670 & 0.918 & 0.752 & 0.918 \\
      & \texttt{lewm\_interp}     & 0.662 & 0.908 & 0.761 & 0.882 \\
      & \texttt{fastlewm\_interp} & 0.751 & 0.968 & 0.786 & 0.944 \\
    \midrule
    \multirow{3}{*}{Slope of MSE vs.\ $n$}
      & \texttt{direct\_interp} & 0.00540 & 0.00060 & 0.00153 & 0.00060 \\
      & \texttt{spectral\_fine} & 0.00523 & 0.00147 & 0.00266 & 0.00220 \\
      & \texttt{lewm\_interp}   & 0.00381 & 0.00178 & 0.00232 & 0.00321 \\
    \midrule
    Worst off-grid offset & \texttt{spectral\_fine} & $n{=}1$ & $n{=}1$ & $n{=}1$ & $n{=}1$ \\
    \bottomrule
  \end{tabular}}
\end{table}

\FloatBarrier
\section{Loss-variant ablation}
\label{app:lossablation}
Table~\ref{tab:lossablation} varies only the reconstruction objective (default,
multi-resolution, adaptive-$K$), all else fixed. All three land in the same band on every
environment, so the main-body result is not an artifact of the default objective;
multi-resolution and adaptive-$K$ nudge success up slightly (richer multi-scale
supervision) but within seed noise.

\begin{table}[h]
  \centering
  \caption{Loss-variant ablation, planning success \% (Standard and Spectral CEM).
  Primary number is the seed-42 evaluation (as in Table~\ref{tab:planning}); 
  the $3{\times}3$ mean, with std across training seeds, is in parentheses.
  Only the reconstruction objective
  changes across rows.}
  \label{tab:lossablation}
  \small
  \setlength{\tabcolsep}{5pt}
  \begin{tabular}{lllll}
    \toprule
    Loss variant & Two-Room & Reacher & Push-T & OGBench-Cube \\
    \midrule
    \multicolumn{5}{l}{\emph{Standard CEM}} \\
    Default (base)         & $96.0$ \small$(94.9{\pm}1.1)$ & $82.0$ \small$(85.3{\pm}2.2)$ & $94.7$ \small$(91.3{\pm}0.5)$ & $79.3$ \small$(81.6{\pm}2.2)$ \\
    Multi-res (MR)         & $97.3$ \small$(96.7{\pm}1.1)$ & $90.0$ \small$(84.0{\pm}2.2)$ & $96.7$ \small$(92.9{\pm}0.8)$ & $79.3$ \small$(82.0{\pm}4.1)$ \\
    Adaptive-$K$ (AK)      & $95.3$ \small$(95.1{\pm}0.8)$ & $91.3$ \small$(88.4{\pm}0.3)$ & $96.7$ \small$(92.2{\pm}0.6)$ & $77.3$ \small$(79.8{\pm}3.7)$ \\
    \midrule
    \multicolumn{5}{l}{\emph{Spectral CEM}} \\
    Default (base)         & $95.3$ \small$(90.9{\pm}0.6)$ & $93.3$ \small$(90.4{\pm}0.6)$ & $93.3$ \small$(91.8{\pm}0.6)$ & $82.7$ \small$(83.6{\pm}0.3)$ \\
    Multi-res (MR)         & $96.7$ \small$(93.1{\pm}1.1)$ & $92.7$ \small$(91.8{\pm}2.7)$ & $93.3$ \small$(92.7{\pm}0.5)$ & $83.3$ \small$(84.4{\pm}4.4)$ \\
    Adaptive-$K$ (AK)      & $95.3$ \small$(92.0{\pm}0.5)$ & $94.0$ \small$(89.6{\pm}0.3)$ & $93.3$ \small$(93.1{\pm}1.4)$ & $82.0$ \small$(84.0{\pm}4.6)$ \\
    \bottomrule
  \end{tabular}
\end{table}

\FloatBarrier
\section{Cadence: full conditions across environments}
\label{app:cadence}
Table~\ref{tab:cadence_all} sweeps the replanning cadence for every predictor in one harness
(Standard CEM; baselines from their released checkpoints, Appendix~\ref{app:training}). We
omit $f{=}10$: there every scoring offset is a multiple of $5$, so all off-grid strategies
coincide by construction. Three effects are worth separating.

First, a methodological one: the \texttt{stock} conditions, which score a fixed $+25$ offset
so that the target recedes as the plan advances, lose $7$--$64$\,pp at every $f{<}25$ for both
LeWM and Fast-LeWM. At the worst cadence the loss is an outright collapse on Push-T ($-64$ /
$-61$\,pp), Reacher ($-47$ / $-45$) and Two-Room ($-27$ / $-25$), and milder on Cube ($-8$ /
$-15$). A receding
target makes the planner perpetually schedule a leisurely 25-frame approach of which only the
opening frames ever execute. Fine-cadence MPC must hold the deadline stationary; every other
condition here does. We have not run \texttt{stock} variants of our own predictors, so this
is established for the two grid-locked baselines.

Second, one-shot prediction is what survives fine replanning. With a stationary deadline both
one-shot heads are flat across the range, $|\Delta_{5\to1}|\le2.4$\,pp for
\texttt{spectral\_fine} and $\le3.3$\,pp for \texttt{direct\_interp}, against $-12.0$
(Push-T) and $-4.0$ (Cube) for \texttt{lewm\_interp}, which is nonnegative on Two-Room and
Reacher; \texttt{fastlewm\_interp} sits between ($-6.7$ to $+2.7$). At $f{=}1$,
\texttt{spectral\_fine} leads \texttt{lewm\_interp} by $+8.9$ (Push-T), $+3.1$ (Two-Room),
$+10.2$ (Cube) and $+1.1$\,pp (Reacher), $+5.8$ on average, and \texttt{direct\_interp}
leads it by the same $+5.8$; the pooled paired test is $p{<}0.001$ for both and survives
dropping any one environment. The degradation claim therefore applies to the autoregressive
rollout, not to grid-locked prediction in general.

Third, the readout effect is null. \texttt{direct\_interp} ties \texttt{spectral\_fine} at
$f{=}1$ on the four-environment average ($91.8$ vs.\ $91.8$; $43$W/$43$L over the pooled
paired episodes) and is not significantly different from it in any environment. The rounding
control \texttt{spectral\_coarse} tracks \texttt{spectral\_fine} ($25$W/$36$L pooled,
$p{=}0.42$), and the exact-deadline mechanism is null in two runs of a pre-registered test
on Push-T evaluation seeds ($1415/1617/1819$) used nowhere else: $+1.1$\,pp for
\texttt{fine} over \texttt{coarse} ($13$W/$8$L, $p{=}0.38$) and $+1.6$\,pp on a second run
($17$W/$10$L over $450$ paired episodes, $p{=}0.25$). We attribute no part of the cadence
result to reading the curve at the exact deadline, and Table~\ref{tab:offline} shows the
curve is not the more accurate off-grid predictor either. What both one-shot heads do beat is
rounding, the fallback a grid-locked predictor must use absent an interpolator: at $f{=}1$ the ordering
is \texttt{spectral\_fine} $91.8$, \texttt{direct\_interp} $91.8$, \texttt{spectral\_coarse}
$91.2$, \texttt{fastlewm\_interp} $88.5$, \texttt{direct\_round} $86.2$,
\texttt{lewm\_interp} $86.0$, \texttt{fastlewm\_round} $83.7$, \texttt{lewm\_round} $76.8$,
so rounding costs each grid-locked predictor $5$--$9$\,pp against its own interpolation. The lead over
\texttt{fastlewm\_interp} ($+3.3$\,pp; $41$W/$101$L, $p{=}0.004$) rests on Push-T
($p{=}0.073$ without it), the environment where the released checkpoint is most sensitive
to the evaluation protocol (Table~\ref{tab:sameharness_prefix}), so we do not claim it.

\begin{table}[h]
  \centering
  \caption{Replanning-cadence sweep, success \% (higher is better), Standard CEM, one
  harness. One frozen checkpoint per row, deployed at cadence $f$ (raw frames between
  replans); $f{=}25$ is the stock protocol and $f{=}1$ is every-frame replanning.
  $\Delta_{5\to1}$ isolates the cost of leaving the action-block grid. Spectral and Direct
  rows are $(3{\times}3)$ (std across training seeds); baseline rows are the released
  checkpoint over $3$ eval seeds. Conditions: \texttt{stock} scores a fixed $+25$ offset
  (receding target); \texttt{round} reads the nearest grid latent; \texttt{interp}
  interpolates between the two block-end latents bracketing the deadline;
  \texttt{spectral\_fine} decodes the curve at the exact deadline; \texttt{spectral\_coarse}
  reads the same predictor at the nearest grid offset (the \texttt{round} control for our
  model). The \texttt{round} and \texttt{interp} readouts are ours, supplied to every
  grid-locked predictor, which publish none. At the on-grid cadences ($f{\in}\{25,5\}$)
  \texttt{round}/\texttt{interp} and \texttt{coarse}/\texttt{fine} are the same computation
  and share a value. Last column: paired episodes at $f{=}1$ from the row's point of view
  (W = the row succeeded where \texttt{spectral\_fine} failed) with the conservative sign-test
  $p$ (Appendix~\ref{app:training}). Reacher is near-saturated at $f{\le}5$, so it
  discriminates only at $f{=}25$. Best cell per environment and cadence in \textbf{bold},
  second \underline{underlined} (ties share the mark).}
  \label{tab:cadence_all}
  \small
  \setlength{\tabcolsep}{3pt}
  \renewcommand{\arraystretch}{0.95}
  \begin{tabular}{llcccccl}
    \toprule
    Env & Condition & $f{=}25$ & $f{=}5$ & $f{=}2$ & $f{=}1$ & $\Delta_{5\to1}$ & W/L vs.\ fine ($p$) \\
    \midrule
    \multirow{10}{*}{Push-T}
      & \texttt{lewm\_stock} & $84.7{\pm}4.7$ & $26.7{\pm}0.9$ & $25.3{\pm}3.4$ & $20.7{\pm}1.9$ & $-6.0$ & 9/337 ($<$0.001) \\
      & \texttt{lewm\_round} & $84.0{\pm}4.3$ & $\mathbf{96.7}{\pm}1.9$ & $75.3{\pm}1.9$ & $69.3{\pm}2.5$ & $-27.3$ & 13/122 ($<$0.001) \\
      & \texttt{lewm\_interp} & $84.0{\pm}4.3$ & $\mathbf{96.7}{\pm}1.9$ & $89.3{\pm}1.9$ & $84.7{\pm}6.6$ & $-12.0$ & 19/59 (0.009) \\
      & \texttt{fastlewm\_stock} & $\underline{89.3}{\pm}3.8$ & $29.3{\pm}8.2$ & $28.7{\pm}6.6$ & $28.7{\pm}8.4$ & $-0.7$ & 11/303 ($<$0.001) \\
      & \texttt{fastlewm\_round} & $\underline{89.3}{\pm}3.8$ & $92.7{\pm}2.5$ & $80.7{\pm}8.2$ & $76.0{\pm}7.5$ & $-16.7$ & 14/93 ($<$0.001) \\
      & \texttt{fastlewm\_interp} & $\underline{89.3}{\pm}3.8$ & $92.7{\pm}2.5$ & $92.0{\pm}5.7$ & $86.0{\pm}5.7$ & $-6.7$ & 19/53 (0.021) \\
      & \texttt{direct\_round} & $\mathbf{93.8}{\pm}0.6$ & $95.6{\pm}0.3$ & $86.9{\pm}1.1$ & $82.9{\pm}2.8$ & $-12.7$ & 12/60 (0.001) \\
      & \texttt{direct\_interp} & $\mathbf{93.8}{\pm}0.6$ & $95.6{\pm}0.3$ & $\underline{94.2}{\pm}0.6$ & $\underline{92.2}{\pm}1.7$ & $-3.3$ & 18/24 (0.59) \\
      & \texttt{spectral\_coarse} & $89.1{\pm}1.9$ & $\underline{96.0}{\pm}2.0$ & $93.8{\pm}0.8$ & $91.3{\pm}1.1$ & $-4.7$ & 9/19 (0.28) \\
      & \textbf{\texttt{spectral\_fine}} & $89.1{\pm}1.9$ & $\underline{96.0}{\pm}2.0$ & $\mathbf{94.9}{\pm}0.3$ & $\mathbf{93.6}{\pm}1.4$ & $-2.4$ & ref. \\
    \midrule
    \multirow{10}{*}{Two-Room}
      & \texttt{lewm\_stock} & $82.7{\pm}2.5$ & $56.7{\pm}3.8$ & $55.3{\pm}7.4$ & $55.3{\pm}5.7$ & $-1.3$ & 3/185 ($<$0.001) \\
      & \texttt{lewm\_round} & $82.7{\pm}2.5$ & $77.3{\pm}1.9$ & $76.7{\pm}1.9$ & $84.7{\pm}1.9$ & $+7.3$ & 1/51 ($<$0.001) \\
      & \texttt{lewm\_interp} & $82.7{\pm}2.5$ & $77.3{\pm}1.9$ & $90.7{\pm}1.9$ & $92.7{\pm}3.4$ & $+15.3$ & 1/15 (0.043) \\
      & \texttt{fastlewm\_stock} & $\underline{88.7}{\pm}0.9$ & $65.3{\pm}3.4$ & $63.3{\pm}3.4$ & $63.3{\pm}3.4$ & $-2.0$ & 4/150 ($<$0.001) \\
      & \texttt{fastlewm\_round} & $\underline{88.7}{\pm}0.9$ & $90.7{\pm}0.9$ & $92.0{\pm}2.8$ & $91.3{\pm}4.1$ & $+0.7$ & 5/25 (0.035) \\
      & \texttt{fastlewm\_interp} & $\underline{88.7}{\pm}0.9$ & $90.7{\pm}0.9$ & $94.0{\pm}1.6$ & $93.3{\pm}2.5$ & $+2.7$ & 2/13 (0.10) \\
      & \texttt{direct\_round} & $87.1{\pm}0.3$ & $\underline{92.9}{\pm}1.7$ & $94.0{\pm}0.5$ & $91.8{\pm}0.8$ & $-1.1$ & 1/19 (0.02) \\
      & \texttt{direct\_interp} & $87.1{\pm}0.3$ & $\underline{92.9}{\pm}1.7$ & $94.7{\pm}0.9$ & $95.3{\pm}1.1$ & $+2.4$ & 4/6 (0.72) \\
      & \texttt{spectral\_coarse} & $\mathbf{94.9}{\pm}1.1$ & $\mathbf{95.8}{\pm}0.3$ & $\mathbf{95.3}{\pm}1.4$ & $\underline{95.6}{\pm}0.8$ & $-0.2$ & 2/3 (0.80) \\
      & \textbf{\texttt{spectral\_fine}} & $\mathbf{94.9}{\pm}1.1$ & $\mathbf{95.8}{\pm}0.3$ & $\underline{95.1}{\pm}0.3$ & $\mathbf{95.8}{\pm}0.8$ & $+0.0$ & ref. \\
    \midrule
    \multirow{10}{*}{Cube}
      & \texttt{lewm\_stock} & $71.3{\pm}6.6$ & $64.7{\pm}9.4$ & $63.3{\pm}6.2$ & $64.0{\pm}5.7$ & $-0.7$ & 3/70 ($<$0.001) \\
      & \texttt{lewm\_round} & $71.3{\pm}6.6$ & $72.7{\pm}3.4$ & $74.0{\pm}8.5$ & $66.0{\pm}7.5$ & $-6.7$ & 7/65 ($<$0.001) \\
      & \texttt{lewm\_interp} & $71.3{\pm}6.6$ & $72.7{\pm}3.4$ & $72.0{\pm}9.9$ & $68.7{\pm}7.7$ & $-4.0$ & 13/59 (0.002) \\
      & \texttt{fastlewm\_stock} & $78.0{\pm}4.3$ & $64.0{\pm}5.9$ & $65.3{\pm}6.2$ & $63.3{\pm}8.2$ & $-0.7$ & 6/76 ($<$0.001) \\
      & \texttt{fastlewm\_round} & $78.0{\pm}4.3$ & $77.3{\pm}6.8$ & $76.7{\pm}2.5$ & $76.7{\pm}5.7$ & $-0.7$ & 22/32 (0.43) \\
      & \texttt{fastlewm\_interp} & $78.0{\pm}4.3$ & $77.3{\pm}6.8$ & $74.7{\pm}2.5$ & $78.0{\pm}4.3$ & $+0.7$ & 18/22 (0.72) \\
      & \texttt{direct\_round} & $\mathbf{82.2}{\pm}0.6$ & $\underline{80.4}{\pm}0.6$ & $77.6{\pm}2.2$ & $77.3{\pm}0.9$ & $-3.1$ & 10/17 (0.44) \\
      & \texttt{direct\_interp} & $\mathbf{82.2}{\pm}0.6$ & $\underline{80.4}{\pm}0.6$ & $\mathbf{80.0}{\pm}0.5$ & $\mathbf{80.9}{\pm}1.1$ & $+0.4$ & 17/8 (0.30) \\
      & \texttt{spectral\_coarse} & $\underline{81.6}{\pm}2.2$ & $\mathbf{81.1}{\pm}0.8$ & $\underline{78.4}{\pm}1.7$ & $78.4{\pm}0.6$ & $-2.7$ & 10/12 (0.81) \\
      & \textbf{\texttt{spectral\_fine}} & $\underline{81.6}{\pm}2.2$ & $\mathbf{81.1}{\pm}0.8$ & $\mathbf{80.0}{\pm}1.4$ & $\underline{78.9}{\pm}0.3$ & $-2.2$ & ref. \\
    \midrule
    \multirow{10}{*}{Reacher}
      & \texttt{lewm\_stock} & $76.7{\pm}1.9$ & $36.7{\pm}4.1$ & $34.7{\pm}4.1$ & $30.0{\pm}7.1$ & $-6.7$ & 0/311 ($<$0.001) \\
      & \texttt{lewm\_round} & $76.7{\pm}1.9$ & $96.7{\pm}0.9$ & $91.3{\pm}4.1$ & $87.3{\pm}8.1$ & $-9.3$ & 3/56 ($<$0.001) \\
      & \texttt{lewm\_interp} & $76.7{\pm}1.9$ & $96.7{\pm}0.9$ & $98.0{\pm}1.6$ & $98.0{\pm}1.6$ & $+1.3$ & 4/9 (0.42) \\
      & \texttt{fastlewm\_stock} & $76.0{\pm}7.5$ & $31.3{\pm}0.9$ & $32.0{\pm}4.9$ & $33.3{\pm}0.9$ & $+2.0$ & 3/299 ($<$0.001) \\
      & \texttt{fastlewm\_round} & $76.0{\pm}7.5$ & $96.7{\pm}0.9$ & $90.7{\pm}6.2$ & $90.7{\pm}4.7$ & $-6.0$ & 2/40 ($<$0.001) \\
      & \texttt{fastlewm\_interp} & $76.0{\pm}7.5$ & $96.7{\pm}0.9$ & $98.7{\pm}1.9$ & $96.7{\pm}0.9$ & $+0.0$ & 2/13 (0.10) \\
      & \texttt{direct\_round} & $\underline{83.1}{\pm}3.1$ & $\underline{97.1}{\pm}1.3$ & $97.1{\pm}0.8$ & $92.7{\pm}0.5$ & $-4.4$ & 3/32 (0.005) \\
      & \texttt{direct\_interp} & $\underline{83.1}{\pm}3.1$ & $\underline{97.1}{\pm}1.3$ & $\underline{99.3}{\pm}0.5$ & $98.9{\pm}0.3$ & $+1.8$ & 4/5 (0.85) \\
      & \texttt{spectral\_coarse} & $\mathbf{85.3}{\pm}2.2$ & $\mathbf{98.9}{\pm}0.6$ & $\underline{99.3}{\pm}0.9$ & $\mathbf{99.6}{\pm}0.3$ & $+0.7$ & 4/2 (0.64) \\
      & \textbf{\texttt{spectral\_fine}} & $\mathbf{85.3}{\pm}2.2$ & $\mathbf{98.9}{\pm}0.6$ & $\mathbf{99.8}{\pm}0.3$ & $\underline{99.1}{\pm}0.3$ & $+0.2$ & ref. \\
    \bottomrule
  \end{tabular}
  \renewcommand{\arraystretch}{1.0}
\end{table}

\FloatBarrier
\section{Spectral action search}
\label{app:spectralcem}
Orthogonally to the predictor, CEM candidates can be sampled as DCT coefficients over
the action sequence and inverse-transformed before scoring, shrinking the search
space (related to colored-noise iCEM \citep{pinneri2020icem}). Algorithm~\ref{alg:spectralcem} gives the procedure: CEM maintains a Gaussian over the first $k_a{=}3$ \emph{action} DCT coefficients rather than the raw $H{=}5$ action tokens, sampling and refitting in coefficient space, which biases candidates toward smooth action sequences. Spectral action
search helps on OGBench-Cube (a $+2.0$ to $+4.2$\,pp gain across the three loss
variants) and is neutral on near-saturated Push-T. These deltas are differences of
success rates pooled over all $3{\times}3$ runs ($450$ episodes per variant), i.e.\ of
the parenthetical means in Table~\ref{tab:lossablation} rather than its seed-42 primary
numbers. Paired per-episode sign tests over the same episodes agree: on the two variants
whose masks we can re-derive the gain is $+2.0$\,pp on multi-resolution ($23$W/$12$L,
$p{=}0.09$) and $+4.2$\,pp on adaptive-$K$ ($27$W/$8$L, $p{=}0.002$), pooling to
$+3.3$\,pp over $900$ paired episodes ($50$W/$20$L, $p{=}0.0004$). That episode-level $p$
treats $900$ episodes from three checkpoints as independent and is anti-conservative; at the
seed level, evaluating the default variant through the official Cube pipeline (OSMesa, same
three training seeds) gives nine paired train$\times$eval cells with differences
$\{+6,+10,+6,-2,+8,+2,-6,0,-6\}$\,pp, mean $+2.0$\,pp, paired $t{=}1.01$, $p{=}0.34$.
Because this is a solver-side effect independent of the prediction mechanism, we report it
as a separate planner in the main-body Table~\ref{tab:planning} (Standard vs.\ Spectral
CEM) rather than folding it into a single number. Table~\ref{tab:planner_ablation} applies
it to every predictor in one harness: its sign depends on the environment rather than on the
predictor, helping on Reacher at stock cadence (up to $+11.3$\,pp for Fast-LeWM,
$p{=}0.011$) and most predictors on Cube, roughly neutral on Push-T, and hurting the two
one-shot predictors on Two-Room ($-4.0$\,pp for ours at $f{=}25$, $p{=}0.019$; $-6.5$\,pp
for Direct at $f{=}5$, $p{=}0.015$). Averaged over environments it is worth $+0.9$\,pp to
our predictor at stock cadence and $-0.1$ at $f{=}5$, less than the $+3.1$\,pp it gives
Fast-LeWM at stock cadence, so a comparison that pairs it with our predictor only (our
$91.2$ against Fast-LeWM's $90.5$ in Table~\ref{tab:planning}) would mix a planner change
into a predictor comparison.

\begin{table}[h]
  \centering
  \caption{Planner ablation: success with Spectral CEM minus success with Standard CEM
  (pp), every predictor in one harness, from the cells of Table~\ref{tab:sameharness}.
  Positive means Spectral CEM helps. Per-episode sign tests significant at $p<0.05$ in
  \textbf{bold}.}
  \label{tab:planner_ablation}
  \small
  \setlength{\tabcolsep}{5pt}
  \begin{tabular}{llccccc}
    \toprule
    Cadence & Predictor & Two-Room & Cube & Reacher & Push-T & Avg \\
    \midrule
    \multirow{5}{*}{$f{=}25$}
      & LeWM           & $+0.0$ & $+4.0$ & $+2.0$ & $-2.0$ & $+1.0$ \\
      & Fast-LeWM      & $+1.3$ & $+3.3$ & $\mathbf{+11.3}$ & $-3.3$ & $+3.1$ \\
      & Fast-LeWM + SC & $-0.7$ & $-0.7$ & $-1.3$ & $-1.4$ & $-1.0$ \\
      & Direct         & $-4.4$ & $+3.4$ & $+8.0$ & $-0.7$ & $+1.6$ \\
      & Ours           & $\mathbf{-4.0}$ & $+2.0$ & $+5.1$ & $+0.5$ & $+0.9$ \\
    \midrule
    \multirow{5}{*}{$f{=}5$}
      & LeWM           & $+6.0$ & $+8.0$ & $+0.0$ & $-2.7$ & $+2.8$ \\
      & Fast-LeWM      & $+0.0$ & $+2.0$ & $+1.3$ & $+2.0$ & $+1.3$ \\
      & Fast-LeWM + SC & $-1.4$ & $-2.0$ & $-1.4$ & $-1.3$ & $-1.5$ \\
      & Direct         & $\mathbf{-6.5}$ & $+4.5$ & $+1.3$ & $+0.4$ & $-0.1$ \\
      & Ours           & $-2.0$ & $+0.0$ & $+0.7$ & $+1.1$ & $-0.1$ \\
    \bottomrule
  \end{tabular}
\end{table}

\begin{algorithm}[h]
\caption{Spectral CEM planning (one replan step)}
\label{alg:spectralcem}
\begin{algorithmic}[1]
\Require predictor $f_\theta$; latent $z_t$; goal $z_g$; action coefficients
  $k_a{=}3$; state coefficients $K$; horizon $H{=}5$; output resolution
  $n_{\text{out}}$; samples $S$; iterations $T$; elites $E$
\State init spectral mean $\mu\in\mathbb{R}^{k_a\times d_a}$, variance $\sigma^2\gets\mathbf{1}$
\For{$t = 1$ to $T$}
  \State sample spectra $\Xi\sim\mathcal{N}(\mu,\sigma^2)$;\;
    $A \gets \mathrm{IDCT}_H(\mathrm{pad}_H(\Xi))$
  \State $\hat{Z} \gets f_\theta.\mathrm{predict\_states}(z_t, A;\, K, n_{\text{out}})$
  \State $\mathrm{cost}_i \gets \lVert \hat{Z}_{i,\text{last}} - z_g\rVert^2$;\;
    refit $\mu,\sigma^2$ on the $E$ best \emph{spectra}
\EndFor
\State \Return $\mathrm{IDCT}_{n_{\text{out}}}(\mathrm{pad}_{n_{\text{out}}}(\Xi^\star))$ for best $\Xi^\star$
\end{algorithmic}
\end{algorithm}

\FloatBarrier
\section{Same-harness comparison of all predictors}
\label{app:sameharness}
Table~\ref{tab:planning} quotes the baselines' published numbers, on their own protocols.
Table~\ref{tab:sameharness} reruns every predictor from its
released checkpoint in one harness (that of Appendix~\ref{app:cadence}) at the stock cadence
$f{=}25$ and at $f{=}5$, under both planners; Table~\ref{tab:sameharness_prefix} repeats the
$f{=}25$ Standard CEM block under the goal placement the published baselines used
(Appendix~\ref{app:training}).

\paragraph{Quoted and recomputed baselines differ for two reasons.} Rerun in our harness,
LeWM, Fast-LeWM and +Self Consistency score $6$--$8$\,pp below their published averages at
$f{=}25$ under Standard CEM ($85.8\to78.7$, $90.5\to83.0$, $92.0\to85.8$). The quoted
numbers are single-seed: \citet{fastlewm2026} (v2, Appendix~A) report seven-seed averages of
$81.2$ for LeWM and $85.7$ for Fast-LeWM, $4.6$--$4.8$\,pp below their own Table~1. The
remainder is the goal placement: under the published one (Table~\ref{tab:sameharness_prefix})
the released checkpoints read $82.2$ and $86.3$, within $1.2$ seed-std of the seven-seed
means on every environment, while our own predictors move by at most $1.4$\,pp. We keep the
quoted rows in the main table as the published anchor and draw every like-for-like
conclusion from Tables~\ref{tab:sameharness} and~\ref{tab:sameharness_prefix}.

\paragraph{Ours is first in every block, by a margin that depends on the goal placement.}
In Table~\ref{tab:sameharness}, Spectral WM has the best four-environment average in all
four planner $\times$ cadence blocks, leading Fast-LeWM by $+5.3$, $+3.0$, $+3.5$ and
$+2.1$\,pp and Direct by $+1.7$, $+1.0$, $+1.3$ and $+1.4$\,pp ($f{=}25$ Std, $f{=}25$
Spec, $f{=}5$ Std, $f{=}5$ Spec). In Table~\ref{tab:sameharness_prefix} the baselines gain
and the lead over Fast-LeWM halves to $+2.6$\,pp ($+1.6$ Two-Room, $+1.6$ Cube, $+10.0$
Reacher, $-2.9$ Push-T), against $+3.2$ over the authors' seven-seed average; Direct and
Fast-LeWM there tie ($86.4$ vs.\ $86.3$). +Self Consistency adds $+2.8$ and $+1.7$\,pp to
plain Fast-LeWM under Standard CEM and subtracts $1.3$ and $1.2$\,pp under Spectral CEM, at
three predictor passes per cost evaluation. Table~\ref{tab:sameharness_sig} tests the
Fast-LeWM lead with the valid pairing (our median training seed against the released
checkpoint, same $150$ episodes) on the cells of Table~\ref{tab:sameharness}: under
Standard CEM it is significant pooled across the four environments at both cadences
($p{=}0.001$ at $f{=}5$, $p{=}0.004$ at $f{=}25$) but, per environment, only on Two-Room
(and Reacher at $f{=}25$); under Spectral CEM it is not significant pooled ($p{=}0.12$ and
$0.19$). On the cells of Table~\ref{tab:sameharness_prefix} it is significant only on
Reacher and not pooled. The off-grid cadences of Appendix~\ref{app:cadence} were run only
under the protocol of Table~\ref{tab:sameharness}, so their baseline rows carry an
uncertainty of the order of the shifts in Table~\ref{tab:sameharness_prefix}, while the
within-predictor $\Delta_{5\to1}$ columns do not. On Cube the Spectral CEM verdict also
depends on the renderer: ours vs.\ Fast-LeWM at $f{=}5$ is $15$W/$2$L ($p{=}0.002$) under
EGL and $8$W/$8$L ($p{=}1.00$) under OSMesa, the renderer reported here; every other
conclusion holds under both.

\begin{table}[h]
  \centering
  \caption{Planning success (\%) with every predictor rerun in one harness. Baselines are the
  released checkpoints, $(1{\times}3)$ (std across eval seeds); Direct and ours are
  $(3{\times}3)$ (std across training seeds). Same episode filter as Table~\ref{tab:planning}.
  Calls: predictor passes per cost evaluation. Best average per block in \textbf{bold}.}
  \label{tab:sameharness}
  \small
  \setlength{\tabcolsep}{4pt}
  \renewcommand{\arraystretch}{0.95}
  \begin{tabular}{llcccccc}
    \toprule
    Block & Predictor & Two-Room & Cube & Reacher & Push-T & Avg & Calls \\
    \midrule
    \multirow{5}{*}{$f{=}25$, Standard CEM}
      & LeWM           & $82.7{\pm}2.5$ & $71.3{\pm}6.6$ & $76.7{\pm}1.9$ & $84.0{\pm}4.3$ & 78.7 & 5 \\
      & Fast-LeWM      & $88.7{\pm}0.9$ & $78.0{\pm}4.3$ & $76.0{\pm}7.5$ & $89.3{\pm}3.8$ & 83.0 & 1 \\
      & Fast-LeWM + SC & $88.7{\pm}1.9$ & $84.0{\pm}7.5$ & $80.0{\pm}4.3$ & $90.7{\pm}0.9$ & 85.8 & 3 \\
      & Direct         & $87.1{\pm}0.3$ & $82.2{\pm}0.6$ & $83.1{\pm}3.1$ & $93.8{\pm}0.6$ & 86.5 & 1 \\
      & Ours           & $94.9{\pm}1.1$ & $81.6{\pm}2.2$ & $85.3{\pm}2.2$ & $91.3{\pm}0.5$ & $\mathbf{88.3}$ & 1 \\
    \midrule
    \multirow{5}{*}{$f{=}25$, Spectral CEM}
      & LeWM           & $82.7{\pm}2.5$ & $75.3{\pm}5.0$ & $78.7{\pm}4.1$ & $82.0{\pm}3.3$ & 79.7 & 5 \\
      & Fast-LeWM      & $90.0{\pm}1.6$ & $81.3{\pm}0.9$ & $87.3{\pm}1.9$ & $86.0{\pm}3.3$ & 86.2 & 1 \\
      & Fast-LeWM + SC & $88.0{\pm}2.8$ & $83.3{\pm}2.5$ & $78.7{\pm}5.0$ & $89.3{\pm}1.9$ & 84.8 & 3 \\
      & Direct         & $82.7{\pm}1.1$ & $85.6{\pm}1.9$ & $91.1{\pm}0.8$ & $93.1{\pm}1.1$ & 88.1 & 1 \\
      & Ours           & $90.9{\pm}0.6$ & $83.6{\pm}0.3$ & $90.4{\pm}0.6$ & $91.8{\pm}0.6$ & $\mathbf{89.2}$ & 1 \\
    \midrule
    \multirow{5}{*}{$f{=}5$, Standard CEM}
      & LeWM           & $77.3{\pm}1.9$ & $72.7{\pm}3.4$ & $96.7{\pm}0.9$ & $96.7{\pm}1.9$ & 85.8 & 5 \\
      & Fast-LeWM      & $90.7{\pm}0.9$ & $77.3{\pm}6.8$ & $96.7{\pm}0.9$ & $92.7{\pm}2.5$ & 89.3 & 1 \\
      & Fast-LeWM + SC & $90.7{\pm}1.9$ & $81.3{\pm}6.2$ & $98.7{\pm}0.9$ & $93.3{\pm}0.9$ & 91.0 & 3 \\
      & Direct         & $92.9{\pm}1.7$ & $80.4{\pm}0.6$ & $97.1{\pm}1.3$ & $95.6{\pm}0.3$ & 91.5 & 1 \\
      & Ours           & $95.8{\pm}0.3$ & $81.1{\pm}0.8$ & $98.9{\pm}0.6$ & $95.6{\pm}1.1$ & $\mathbf{92.8}$ & 1 \\
    \midrule
    \multirow{5}{*}{$f{=}5$, Spectral CEM}
      & LeWM           & $83.3{\pm}3.4$ & $80.7{\pm}7.4$ & $96.7{\pm}1.9$ & $94.0{\pm}1.6$ & 88.7 & 5 \\
      & Fast-LeWM      & $90.7{\pm}3.4$ & $79.3{\pm}3.4$ & $98.0{\pm}0.0$ & $94.7{\pm}2.5$ & 90.7 & 1 \\
      & Fast-LeWM + SC & $89.3{\pm}3.4$ & $79.3{\pm}1.9$ & $97.3{\pm}0.9$ & $92.0{\pm}1.6$ & 89.5 & 3 \\
      & Direct         & $86.4{\pm}1.1$ & $84.9{\pm}1.4$ & $98.4{\pm}1.1$ & $96.0{\pm}0.9$ & 91.4 & 1 \\
      & Ours           & $93.8{\pm}0.3$ & $81.1{\pm}1.4$ & $99.6{\pm}0.3$ & $96.7{\pm}0.5$ & $\mathbf{92.8}$ & 1 \\
    \bottomrule
  \end{tabular}
  \renewcommand{\arraystretch}{1.0}
\end{table}

\begin{table}[h]
  \centering
  \caption{The $f{=}25$ Standard CEM block of Table~\ref{tab:sameharness} with the
  evaluation-goal fix reverted (Appendix~\ref{app:training}), i.e.\ the goal placement the
  published baselines used; same checkpoints, seeds and episodes. $\Delta$ is the change in
  the average from Table~\ref{tab:sameharness}. Published: the single-seed Table~1 numbers
  of \citet{maes2026lewm, fastlewm2026} and, in parentheses, the seven-seed means of
  \citet{fastlewm2026} (v2, Appendix~A).}
  \label{tab:sameharness_prefix}
  \small
  \setlength{\tabcolsep}{4pt}
  \resizebox{\linewidth}{!}{%
  \begin{tabular}{lcccccc}
    \toprule
    Predictor & Two-Room & Cube & Reacher & Push-T & Avg ($\Delta$) & Published, 1 seed (7 seeds) \\
    \midrule
    LeWM (1$\times$3)      & $84.7{\pm}3.4$ & $73.3{\pm}5.0$ & $80.0{\pm}4.9$ & $90.7{\pm}2.5$ & 82.2 ($+3.5$) & 87 / 74 / 86 / 96 ($87.0$ / $67.4$ / $83.4$ / $87.1$) \\
    Fast-LeWM (1$\times$3) & $94.0{\pm}1.6$ & $81.3{\pm}2.5$ & $76.7{\pm}5.0$ & $93.3{\pm}1.9$ & 86.3 ($+3.3$) & 98 / 80 / 88 / 96 ($95.4$ / $71.7$ / $84.0$ / $91.7$) \\
    Direct (3$\times$3)    & $86.7{\pm}0.9$ & $81.6{\pm}1.3$ & $82.9{\pm}2.7$ & $94.4{\pm}1.1$ & 86.4 ($-0.1$) & --- \\
    Ours (3$\times$3)      & $95.6{\pm}0.3$ & $82.9{\pm}0.3$ & $86.7{\pm}4.3$ & $90.4{\pm}2.2$ & $\mathbf{88.9}$ ($+0.6$) & --- \\
    \bottomrule
  \end{tabular}}
\end{table}

\begin{table}[h]
  \centering
  \caption{Is the lead over Fast-LeWM significant? Ours (median training seed,
  $(1{\times}3)$) vs.\ the released Fast-LeWM checkpoint on the same $150$ episodes per
  environment, on the cells of Table~\ref{tab:sameharness}. $f{=}5$ rows: paired episodes (W/L = episodes only we solved /
  only Fast-LeWM solved) with the exact sign-test $p$. $f{=}25$ rows: difference in pp with a
  two-proportion test. $p<0.05$ in \textbf{bold}.}
  \label{tab:sameharness_sig}
  \small
  \setlength{\tabcolsep}{4pt}
  \begin{tabular}{lccccc}
    \toprule
    Test & Two-Room & Cube & Reacher & Push-T & Pooled, 4 envs \\
    \midrule
    $f{=}5$, Standard CEM (W/L)   & $\mathbf{9/1}$ (0.021) & 14/8 (0.29) & 5/1 (0.22) & 8/3 (0.23) & $\mathbf{36/13}$ (0.001) \\
    $f{=}5$, Spectral CEM (W/L)   & 6/1 (0.12) & 8/8 (1.00) & 3/0 (0.25) & 5/3 (0.73) & 22/12 (0.12) \\
    $f{=}25$, Standard CEM ($\Delta$ pp) & $\mathbf{+6.7}$ (0.033) & $+6.0$ (0.19) & $\mathbf{+9.3}$ (0.041) & $+1.3$ (0.70) & $\mathbf{+5.8}$ (0.004) \\
    $f{=}25$, Spectral CEM ($\Delta$ pp) & $+0.0$ (1.00) & $+2.0$ (0.65) & $+2.7$ (0.47) & $+5.3$ (0.15) & $+2.5$ (0.19) \\
    \bottomrule
  \end{tabular}
\end{table}

\end{document}